%% file: main.tex
\pdfoutput=1
\documentclass[10pt,journal,compsoc]{IEEEtran}
\usepackage[T1]{fontenc}
\usepackage{amsmath,amssymb}
\usepackage{graphicx}
\usepackage{placeins}
\usepackage{caption}
\renewcommand{\thetable}{\Roman{table}}
\usepackage{booktabs,array,tabularx,multirow}
\usepackage{xcolor,xspace}
\usepackage{colortbl}
\definecolor{cwTableGroup}{HTML}{EFEFEF}
\definecolor{cwTableOurs}{HTML}{DCEFF8}
\definecolor{cwUrlPink}{HTML}{E11D74}
\newcolumntype{Y}{>{\centering\arraybackslash}X}
\usepackage{cite}
\usepackage[breaklinks,colorlinks,linkcolor=blue,citecolor=blue,urlcolor=cwUrlPink]{hyperref}
\hypersetup{
  pdftitle={CoWorld: Expanding World Modeling to Diverse and Realistic Multi-Agent Environments},
  pdfauthor={Teng Hu, Songhang Shen, Mingchun Lu, Yuheng Chen, Jiachang Zhang, Yi Lu, Jiangning Zhang, Lizhuang Ma, Ran Yi, Dacheng Tao}
}
\usepackage[capitalize]{cleveref}
\newcommand{\dataset}{CoWorld Data\xspace}

\newcommand{\hutnew}[1]{#1}
\newcommand{\final}[1]{#1}
\newcommand{\coworldteaseronpageone}{}
\newsavebox{\coworldteaserbox}
\begin{document}
\title{CoWorld: Expanding World Modeling to Diverse and Realistic Multi-Agent Environments}
\author{Teng Hu, Songhang Shen, Mingchun Lu, Yuheng Chen, Jiachang Zhang, Yi Lu, \\Jiangning Zhang, Lizhuang Ma, Ran Yi, Dacheng Tao
\IEEEcompsocitemizethanks{%
\IEEEcompsocthanksitem T. Hu, S. Shen, M. Lu, Y. Chen, Jiachang Zhang, Y. Lu, L. Ma, and R. Yi are with the Department of Computer Science and Engineering, Shanghai Jiao Tong University, Shanghai 200240, China.
\IEEEcompsocthanksitem Jiangning Zhang is with the Institute of Cyber-Systems and Control, Zhejiang University, Hangzhou, China.
\IEEEcompsocthanksitem D. Tao is with the Nanyang Technological University, Singapore.
\IEEEcompsocthanksitem Corresponding author: Ran Yi (ranyi@sjtu.edu.cn).}}
\markboth{}{}

\sbox{\coworldteaserbox}{\begin{minipage}{\textwidth}
\centering
\includegraphics[width=1.0\textwidth]{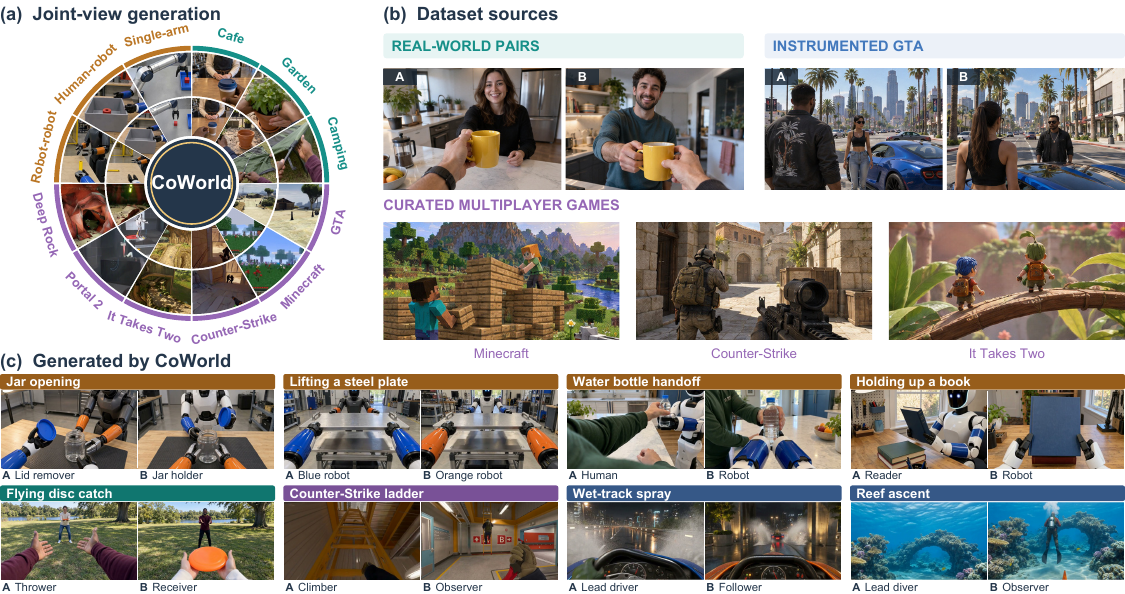}
\captionof{figure}{\textbf{Data sources and paired-view generation in CoWorld.} (a) Left-view crops of the input (inner ring) and a predicted frame (outer ring). (b) Representative scenes of two-wearer recording, instrumented GTA~V capture, and curation from three public multiplayer games. (c) Synchronized predictions from CoWorld Model.}
\label{fig:overview}
\end{minipage}}

\IEEEtitleabstractindextext{
\vspace{-14pt}
\noindent\makebox[\linewidth][c]{\usebox{\coworldteaserbox}}
\par\vspace{6pt}
\begin{abstract}
Video world models hold strong promise for physical AI, interactive simulation, and human--AI collaboration, yet most existing frameworks assume a single agent observing from a single viewpoint. Extending world modeling to realistic multi-agent environments introduces three critical challenges: data scarcity and domain fragmentation between control-free real-world recordings and single-title game simulators, heterogeneous control and event representations across real and virtual sources, and cross-view adaptation overhead where bespoke cross-view or action-encoding branches degrade pretrained video priors. To address these challenges, we introduce CoWorld, a unified dataset-and-modeling framework spanning everyday human interactions and multiplayer games. First, \dataset comprises 415~view-hours of annotated video, combining two-wearer real-world first-person recordings (80~view-hours) with instrumented Grand Theft Auto~V (GTA~V) sessions (80~view-hours) and curated player views from Minecraft, Counter-Strike, and It Takes Two (255~view-hours). Second, a unified temporal annotation protocol aligns participant actions, shared scene events, and per-view camera motion on one timeline, distinguishing simulator controls from visually inferred actions while recording which views corroborate each event. Third, we propose CoWorld Model, combining synchronized side-by-side view packing with unified semantic control conditioning that serializes heterogeneous camera trajectories and controls into a single timed prompt. By directly reusing a pretrained video generator's native visual and text pathways without domain-specific control encoders, CoWorld Model enables efficient joint-view adaptation while preserving pretrained priors. Extensive evaluations across all five real and virtual sources show that CoWorld Model outperforms existing multi-agent world models overall in cross-view consistency, visual quality, and motion fidelity, while generalizing zero-shot to unseen multiplayer games and embodied manipulation scenarios. Project page: \href{https://sjtuplayer.github.io/projects/CoWorld/}{https://sjtuplayer.github.io/projects/CoWorld/}.
\end{abstract}
}
\maketitle
\IEEEdisplaynontitleabstractindextext

\input{secs/1_introduction}
\input{secs/2_related_work}
\input{secs/3_dataset}
\input{secs/4_method}
\input{secs/5_experiments}
\input{secs/6_conclusion}

\bibliographystyle{IEEEtran}
\bibliography{dataset_refs}

\clearpage
\setcounter{section}{0}
\setcounter{subsection}{0}
\setcounter{subsubsection}{0}
\setcounter{figure}{0}
\setcounter{table}{0}
\setcounter{secnumdepth}{3}
\renewcommand{\thesection}{\Roman{section}}
\renewcommand{\thesubsection}{\thesection.\arabic{subsection}}
\renewcommand{\thesubsubsection}{\thesubsection.\arabic{subsubsection}}
\renewcommand{\thefigure}{S\arabic{figure}}
\renewcommand{\thetable}{S\arabic{table}}
\renewcommand{\theHsection}{supp.\Roman{section}}
\renewcommand{\theHsubsection}{supp.\Roman{section}.\arabic{subsection}}
\renewcommand{\theHsubsubsection}{supp.\Roman{section}.\arabic{subsection}.\arabic{subsubsection}}
\renewcommand{\theHfigure}{supp.S\arabic{figure}}
\renewcommand{\theHtable}{supp.S\arabic{table}}
\renewcommand{\dbltopfraction}{0.92}
\renewcommand{\textfraction}{0.06}
\renewcommand{\floatpagefraction}{0.8}
\renewcommand{\dblfloatpagefraction}{0.82}
\raggedbottom
\twocolumn[\begin{center}{\Large\bfseries CoWorld: Expanding World Modeling to Diverse and Realistic Multi-Agent Environments\\[4pt]{\large Supplementary Material}}\end{center}\vspace{1.2em}]

\input{secs/supplementary}
\FloatBarrier
\end{document}

%% file: secs/1_introduction.tex
\section{Introduction}
\label{sec:intro}
\ifdefined\coworldteaseronpageone\else
\begin{figure*}[t]
\centering
\includegraphics[width=0.95\textwidth]{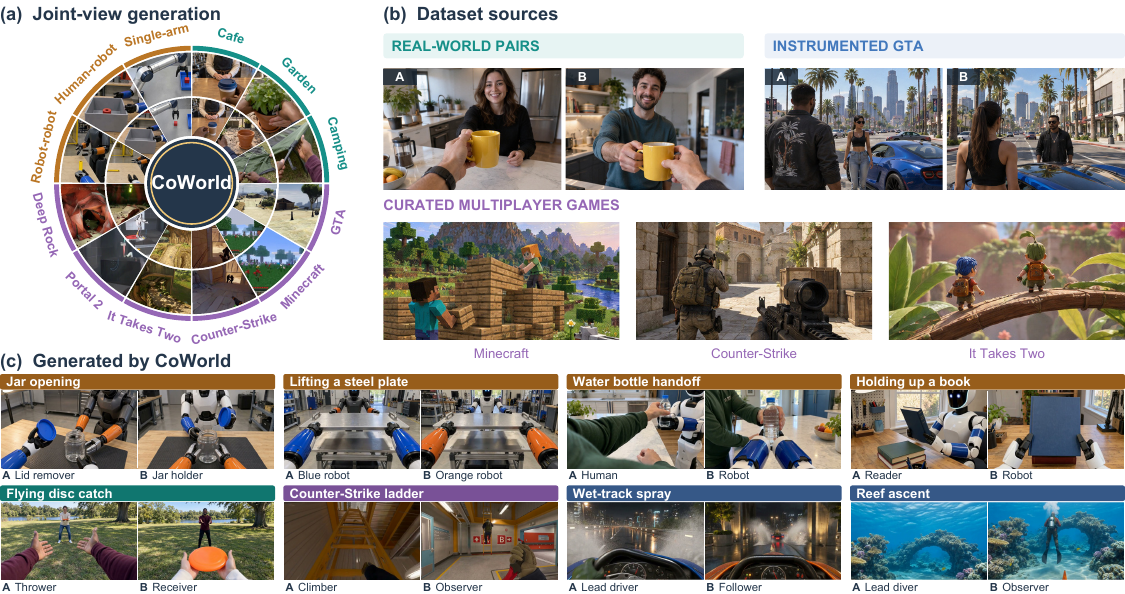}
\caption{\hutnew{\textbf{Data sources and paired-view generation in CoWorld.}} (a) Left-view crops of the input (inner ring) and a predicted frame (outer ring). (b) Representative scenes of two-wearer recording, instrumented GTA~V capture, and curation from three public multiplayer games. (c) Synchronized predictions from CoWorld Model.}
\label{fig:overview}
\end{figure*}
\fi
World models have emerged as a foundational paradigm for physical AI, interactive virtual environments, and human--AI collaboration, enabling agents to anticipate action consequences, plan ahead, and learn policies directly from visual observations~\cite{mw2worldmodels,mw2planet,mw2dreamerv3,mw2unisim,mw2combo}. Driven by rapid advances in generative video modeling, recent systems can now synthesize temporally coherent visual rollouts conditioned on actions and camera trajectories~\cite{mw2unisim,mw2genie}. However, most existing approaches remain inherently confined to a single agent observing from a single viewpoint. Extending world modeling to realistic multi-agent environments, where multiple participants jointly reshape a shared physical world while perceiving it through distinct partial views due to occlusions, spatial layouts, and independent camera motions (Fig.~\ref{fig:overview}(c)), represents a critical next frontier~\cite{mw2solaris,mw2multiworld,mw2mira}.

Realizing generalizable multi-agent world modeling across both real and virtual worlds introduces three fundamental challenges. \textbf{(1) Data scarcity and domain fragmentation:} synchronized multi-participant recordings are costly to scale; existing real-world multiview datasets~\cite{mw2egoexo,mw2aea,mw2comind,mw2multiego} cover constrained daily or staged settings without explicit controls, whereas multiplayer game corpora~\cite{mw2solaris,mw2multiworld,mw2mira} remain confined to individual titles and narrow virtual domains. \textbf{(2) Control and semantic heterogeneity:} real-world footage lacks recorded keystrokes while games expose incompatible action schemas and camera conventions, leaving no unified temporal supervision aligning who acted, what changed in the scene, and how each camera moved. \textbf{(3) Cross-view adaptation tension:} existing multi-agent models typically insert bespoke cross-view branches or domain-specific control encoders outside pretrained video backbones, complicating optimization, risking visual degradation, and impeding cross-domain transfer.

To bridge data scarcity and semantic heterogeneity across domains, we introduce \textbf{\dataset} together with a \textbf{unified temporal annotation protocol} (Fig.~\ref{fig:overview}, Section~\ref{sec:dataset}). Specifically, \dataset spans \textbf{415~view-hours of annotated video} across five complementary sources: 80~view-hours of two-wearer real-world recordings (over 300 pairs, enriched with identity augmentation for appearance diversity), 80~view-hours of instrumented GTA~V sessions, and 255~view-hours curated from Minecraft, Counter-Strike, and It Takes Two. Emphasizing broad scene and interaction diversity across indoor, outdoor, urban, natural, and stylized worlds, the corpus encompasses \textbf{over 2,000 distinct scene labels} across \textbf{more than 54,000 scene intervals} and \textbf{over 90,000 annotated interactions} spanning \textbf{11 interaction families}, ranging from everyday navigation and object manipulation to vehicle operation, construction, and coordinated combat. To make these heterogeneous sources interoperable under one semantic space, our \textbf{unified temporal annotation protocol} aligns participant-grounded actions, shared scene events, and per-view camera motion on a single episode timeline with explicit visual-evidence links across all five domains.

Building on \dataset, we propose \textbf{CoWorld Model}, which resolves the cross-view adaptation tension without introducing auxiliary cross-view branches or domain-specific control encoders (Section~\ref{sec:method}). CoWorld Model pairs \textbf{synchronized side-by-side view packing} with \textbf{unified semantic control conditioning} to adapt the pretrained MiniMax-H3 video generator (hereafter H3). Packing both views onto a shared composite canvas allows H3's native spatiotemporal self-attention to directly enforce cross-view coherence, while translating heterogeneous trajectories and controls into one storyboard-like prompt processed by H3's native text pathway preserves pretrained visual priors and enables efficient, collapse-resistant joint-view training. Across all five sources, CoWorld Model outperforms existing multiplayer world models overall in cross-view consistency, visual quality, and motion fidelity (Section~\ref{sec:experiments}), while generalizing zero-shot to unseen multiplayer games and embodied manipulation, including \final{robot--robot and human--robot collaboration} (Sections~\ref{sec:qualitative_capabilities} and~\ref{sec:robotics_transfer}).

Our main contributions are summarized as follows:
\begin{itemize}
\item We introduce \textbf{\dataset}, a \textbf{415-view-hour} multi-agent video corpus uniting two-wearer real-world recordings, instrumented GTA~V sessions, and three curated multiplayer games, spanning \textbf{over 2,000 scene labels} (\textbf{more than 54,000 scene intervals}) and \textbf{over 90,000 interactions across 11 families} with broad scene and interaction diversity across real and virtual domains.
\item We design a \textbf{unified temporal annotation protocol} that disentangles participant actions, shared scene events, and per-view camera motion on a common episode timeline with entity grounding and explicit visual-evidence links across all five sources.
\item We propose \textbf{CoWorld Model}, combining \textbf{synchronized side-by-side view packing} with \textbf{unified semantic control conditioning} to adapt a pretrained video generator via its native visual and text pathways without domain-specific control encoders, achieving superior cross-view consistency, visual quality, and motion fidelity alongside strong zero-shot generalization to unseen games and embodied manipulation.
\end{itemize}

%% file: secs/2_related_work.tex
\section{Related Work}
\label{sec:related}

\begin{table*}[t]
\centering
\caption{\textbf{Observation and control signals in world model datasets.} Multi-agent denotes time-aligned views from distinct participants. Controls are recorded action signals. Geometry/state includes camera poses, depth, scans, or simulator states. A check denotes a feature documented in at least one subset and a dash denotes an undocumented feature. $^{*}$A subset of Ego4D includes synchronized participant views.}
\label{tab:positioning}
\begingroup
\fontsize{8}{9}\selectfont
\setlength{\tabcolsep}{2.5pt}
\renewcommand{\arraystretch}{0.95}
\begin{tabularx}{\textwidth}{p{0.15\textwidth}>{\centering\arraybackslash}p{0.085\textwidth}>{\centering\arraybackslash}p{0.035\textwidth}>{\centering\arraybackslash}p{0.042\textwidth}>{\centering\arraybackslash}p{0.085\textwidth}>{\centering\arraybackslash}p{0.115\textwidth}>{\centering\arraybackslash}p{0.12\textwidth}X}
\toprule
\textbf{Dataset} & \textbf{Multi-agent} & \textbf{Real} & \textbf{Game} & \textbf{Controls} & \textbf{Geometry/state} & \textbf{Coverage} & \textbf{Main setting} \\
\midrule
\rowcolor{cwTableGroup}
\multicolumn{8}{c}{\rule{0pt}{8pt}\textbf{Spatial exploration and 4D video}} \\
Sekai~\cite{mw2sekai} & -- & \(\checkmark\) & -- & -- & \(\checkmark\) & Multi-scene & Worldwide exploration \\
Sekai2~\cite{mw2sekai2} & -- & \(\checkmark\) & -- & -- & \(\checkmark\) & Multi-scene & Long-form exploration \\
SpatialVID~\cite{mw2spatialvid} & -- & \(\checkmark\) & -- & -- & \(\checkmark\) & Multi-scene & Dynamic scenes \\
OmniWorld~\cite{mw2omniworld} & -- & \(\checkmark\) & \(\checkmark\) & -- & \(\checkmark\) & Multi-domain & Multiple 4D domains \\
\addlinespace[1pt]
\rowcolor{cwTableGroup}
\multicolumn{8}{c}{\rule{0pt}{8pt}\textbf{Human-centered egocentric video}} \\
Ego4D~\cite{mw2ego4d} & \(\checkmark^{*}\) & \(\checkmark\) & -- & -- & \(\checkmark\) & Multi-activity & Daily activities \\
Ego-Exo4D~\cite{mw2egoexo} & -- & \(\checkmark\) & -- & -- & \(\checkmark\) & Multi-activity & Skilled activities \\
AEA~\cite{mw2aea} & \(\checkmark\) & \(\checkmark\) & -- & -- & \(\checkmark\) & Multi-activity & Daily activities with two wearers \\
CoMind~\cite{mw2comind} & \(\checkmark\) & \(\checkmark\) & -- & -- & \(\checkmark\) & Cooking & Collaborative kitchen tasks \\
MultiEgo~\cite{mw2multiego} & \(\checkmark\) & \(\checkmark\) & -- & -- & \(\checkmark\) & 5 scenes & Five staged social scenes \\
Ego-1K~\cite{mw2ego1k} & -- & \(\checkmark\) & -- & -- & \(\checkmark\) & Object use & Hand--object interaction \\
\addlinespace[1pt]
\rowcolor{cwTableGroup}
\multicolumn{8}{c}{\rule{0pt}{8pt}\textbf{Interactive games and multiplayer data}} \\
RetroAct~\cite{mw2retroact} & -- & -- & \(\checkmark\) & \(\checkmark\) & -- & Multi-game & Many retro games \\
WildWorld~\cite{mw2wildworld} & -- & -- & \(\checkmark\) & \(\checkmark\) & \(\checkmark\) & 1 game & One action role-playing game \\
Solaris~\cite{mw2solaris} & \(\checkmark\) & -- & \(\checkmark\) & \(\checkmark\) & -- & 1 game & Minecraft \\
MultiWorld~\cite{mw2multiworld} & \(\checkmark\) & -- & \(\checkmark\) & \(\checkmark\) & -- & 2 domains & It Takes Two and robotic manipulation \\
MIRA~\cite{mw2mira} & \(\checkmark\) & -- & \(\checkmark\) & \(\checkmark\) & \(\checkmark\) & 1 game & Rocket League \\
X-Ego-CS~\cite{mw2xego} & \(\checkmark\) & -- & \(\checkmark\) & \(\checkmark\) & \(\checkmark\) & 1 game & Counter-Strike \\
EgoCS-400K~\cite{mw2egocs} & \(\checkmark\) & -- & \(\checkmark\) & \(\checkmark\) & \(\checkmark\) & 1 family & Counter-Strike \\
\addlinespace[1pt]
\midrule
\rowcolor{cwTableOurs}
\textbf{CoWorld Data} & \(\checkmark\) & \(\checkmark\) & \(\checkmark\) & \(\checkmark\) & \(\checkmark\) & 5 sources & Everyday interactions and four games\\
\bottomrule
\end{tabularx}
\endgroup
\end{table*}

\subsection{World Models}
\noindent\textbf{Single-agent world models.} Early world models such as World Models, PlaNet, and DreamerV3 learn latent dynamics from visual observations for planning and policy learning~\cite{mw2worldmodels,mw2planet,mw2dreamerv3}. Building on large-scale video diffusion, subsequent works expanded action conditioning from language and low-level controls in UniSim~\cite{mw2unisim} to interactive gameplay synthesis in GameNGen and DIAMOND~\cite{mw2gamengen,mw2diamond} and latent action discovery in Genie and Genie~3~\cite{mw2genie,mw2genie3}. More recently, the Matrix-Game series~\cite{mw2matrixgame,mw2matrixgame2,mw2matrixgame3,mw2matrixgame4} has advanced streaming generation, long-horizon memory, and engine-guided rendering, while WorldPlay and SolarWM~\cite{mw2worldplay,mw2solarwm} strengthen geometric camera control over extended rollouts. Crucially, these single-agent paradigms assume a single observing viewpoint; extending them to multi-agent settings requires every scene change induced by one participant to propagate consistently across every observing view.

\noindent\textbf{Multi-agent world models.} Early multi-agent world models target individual simulators or narrow domains: Solaris~\cite{mw2solaris} learns paired Minecraft dynamics via staged single- and multi-player training, MultiWorld~\cite{mw2multiworld} covers cooperative gameplay and robotics (including a Concat-View packing baseline), and MIRA~\cite{mw2mira} predicts four Rocket League views evaluated against game state. \final{COMBO~\cite{mw2combo} composes per-agent diffusion scores over an estimated global state for cooperative planning rather than jointly generating synchronized multi-view videos.} To broaden open-domain realism, MetaWorld~\cite{mw2metaworld} decomposes monocular footage into ego-motion and subject trajectories for cross-branch world-state alignment, while \final{ME-World~\cite{mw2meworld} jointly denoises egocentric streams via projected 3D skeletons, Pl\"ucker rays, and warped geometric memory, requiring calibrated 3D geometry absent in uninstrumented videos.} Architecturally, recent frameworks coordinate views via relative camera geometry~\cite{mw2prismaworld}, pose-conditioned retrieval~\cite{mw2consistworld}, inter-agent communication~\cite{mw2gammaworld,mw2multics}, or distributed state exchange (WorldCast~\cite{mw2worldcast})\final{; MASS~\cite{mw2mass} decouples a schema-bound logic engine from per-camera rendering for scalable games, but its typed entity schemas cannot cover unstructured real-world scenes.}

\final{IC-World~\cite{mw2icworld} packs views into a grid for in-context generation with GRPO rewards, but conditions only on a shared prompt with unconstrained cameras rather than per-view controls; CoCode-World~\cite{mw2cocodeworld} concatenates paired views on H3 with LoRA, yet renders from external 3D proxy videos rather than predicting action-driven dynamics from RGB frames. For control,} LiveAct~\cite{mw2liveact} modulates heterogeneous actions through language and spatial adapters, and \final{H3-World~\cite{h3world} adapts H3 for single-view gameplay via discrete key clauses and custom temporal attention routing.} In contrast, CoWorld Model preserves a single pretrained H3 generator \final{with its native self-attention and text pathways unmodified} across real and virtual domains: side-by-side view packing \final{learns coupled dynamics directly from RGB pairs without 3D proxies, typed schemas, or bespoke cross-view modules}, while timed left- and right-view instructions provide one unified\final{, controllable} interface \final{that preserves pretrained priors (outperforming H3-World across all metrics in Table~\ref{tab:gta_architecture}) and generalizes across} both multi-participant scenes and dual-camera robot setups.

\subsection{World Model Datasets}
\noindent\textbf{Spatial exploration and 4D video.} Large-scale spatial video corpora primarily target single-camera exploration and 4D reconstruction: Sekai~\cite{mw2sekai} and Sekai2~\cite{mw2sekai2} scale walking and drone trajectories with temporally grounded captions and location revisits, SpatialVID~\cite{mw2spatialvid} adds depth and motion masks, OmniWorld~\cite{mw2omniworld} combines game and real footage for 4D modeling, and SolarWM~\cite{mw2solarwm} standardizes camera geometry across sources. However, these single-view corpora do not capture synchronized multi-participant perspectives or participant-grounded interactions.

\noindent\textbf{Human-centered egocentric video.} Real-world multiview datasets vary widely in pairing and scope: Ego-Exo4D~\cite{mw2egoexo} pairs wearable footage with external cameras, Ego-1K~\cite{mw2ego1k} mounts multiple cameras on one wearer, and Ego4D~\cite{mw2ego4d} offers synchronized participant views only on a subset. Recent multi-wearer corpora, including Aria Everyday Activities (AEA)~\cite{mw2aea} (53 pairs), CoMind~\cite{mw2comind} (collaborative cooking), and MultiEgo~\cite{mw2multiego} (five wearers in staged social scenes), record simultaneous perspectives but remain limited to constrained indoor settings without explicit control signals or paired virtual domains.

\noindent\textbf{Interactive games and multiplayer data.} Game corpora offer ground-truth controls, yet remain largely single-player (RetroAct~\cite{mw2retroact}, WildWorld~\cite{mw2wildworld}) or confined to individual multiplayer titles, including Minecraft (Solaris~\cite{mw2solaris}), It Takes Two (MultiWorld~\cite{mw2multiworld}), Rocket League (MIRA~\cite{mw2mira}), and Counter-Strike (X-Ego-CS~\cite{mw2xego}, EgoCS-400K~\cite{mw2egocs}).

In contrast, \dataset bridges real and virtual regimes across five complementary sources (Table~\ref{tab:positioning}), combining diverse two-wearer real-world recordings, instrumented GTA~V sessions linking player controls to shared server states, and three curated multiplayer games. Inspired by structured high-resolution curation~\cite{ultravideo}, our unified timeline pairs every temporal action caption with shared intervals, participant and target identifiers, and explicit visual-evidence links.

%% file: secs/3_dataset.tex
\begin{figure*}[t]
    \centering
    \includegraphics[width=\textwidth]{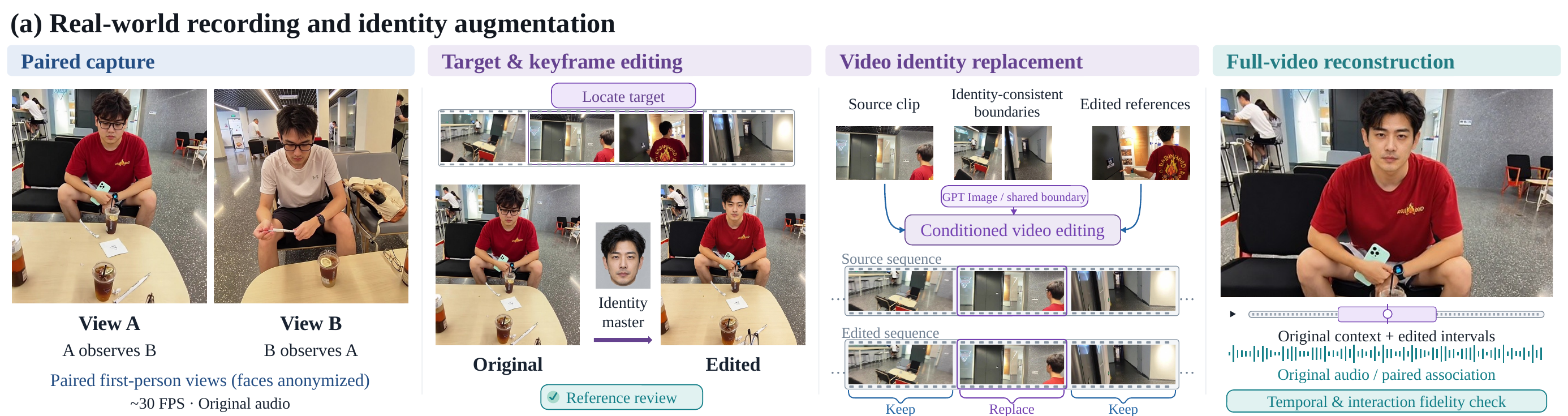}
    \par\vspace{4pt}
    \includegraphics[width=\textwidth]{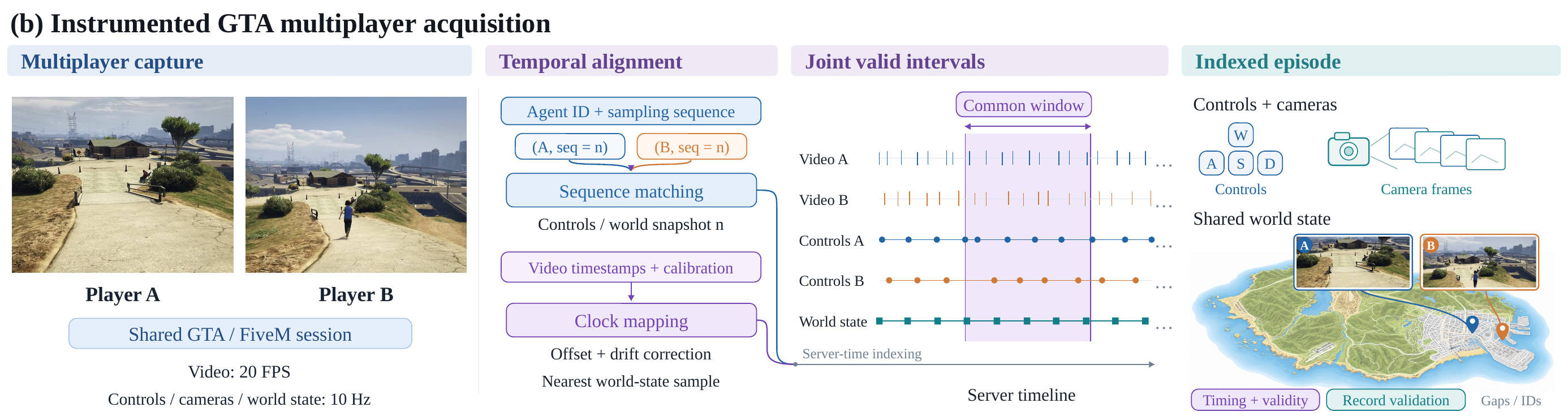}

    \caption{\hutnew{\textbf{Paired video collection.}}
    (a) Each participant records a first-person view of the interaction \hutnew{(faces on the left are anonymized for display)}; identity edits preserve the original timing and audio.
    (b) In GTA~V, sample indices link player controls to world states, and clock calibration aligns both video streams to server time.
    The GTA~V rates are capture targets.}
    \label{fig:acquisition_pipelines}
    \label{fig:real_world_pipeline}
    \label{fig:gta_capture_pipeline}
\end{figure*}

\section{CoWorld Data}
\label{sec:dataset}
\hutnew{\dataset spans 415~view-hours of synchronized paired-view video across five complementary real and virtual sources: 80~view-hours of two-wearer real-world recordings, 80~view-hours of instrumented GTA~V gameplay, and 255~view-hours curated from Minecraft (100~view-hours), Counter-Strike (100~view-hours), and It Takes Two (55~view-hours), where one view-hour denotes one hour of single-camera footage (paired-duration accounting is detailed in Part~I of the supplementary material). Beyond raw video, we construct multi-layer temporal annotations aligning participant-grounded actions, shared scene events, per-view camera motion, and scene attributes on a unified episode timeline. Below, we introduce} \final{our real-world and virtual data sources (Sections~\ref{sec:real_collection}--\ref{sec:virtual_collection})}\hutnew{, present the unified episode schema and three-layer temporal annotation protocol (Section~\ref{sec:dataset_unified}), and analyze corpus statistics across scenes, interactions, and camera dynamics (Section~\ref{sec:dataset_analysis}).}

\subsection{Real-World Human Recordings}
\label{sec:real_collection}
Our real-world human subset comprises 80 annotated view-hours across 310 recording pairs (620 first-person streams). Each human recording pair follows two participants through the same activity, with one camera per wearer (Fig.~\ref{fig:acquisition_pipelines}(a)). Below, we detail the paired acquisition and synchronization workflow, followed by a boundary-conditioned identity-augmentation pipeline that broadens appearance diversity while preserving original timing and interaction fidelity.

\subsubsection{Data Acquisition and Diversity}
\noindent\textbf{Scenes and interactions.} \hutnew{We pair natural everyday interactions with compatible public venues during collection to broaden environmental and behavioral diversity.} Locations span educational buildings, offices, service facilities, roads, plazas, parks, shops, transit hubs, and sports facilities; activities cover navigation (following, yielding, giving directions), joint manipulation (handing over or carrying an object), environmental changes (opening or closing a door), and coordination (waiting, meeting, dividing a task), with empirical shares reported in Section~\ref{sec:dataset_analysis}.

\noindent\textbf{\hutnew{Paired recording and synchronization.}} Each wearer captures first-person video (primarily with RayNeo V4 AI glasses at $\approx$30~FPS) alongside ambient sound and natural speech. Both participants coordinate their start times and record continuously so that activity transitions and surrounding visual context remain intact\hutnew{, with all recordings captured in designated public areas}. \hutnew{Because manual starts do not guarantee frame-level alignment, we retain full-fidelity originals alongside standardized archival streams and perform shared-audio temporal synchronization across each pair, trimming offset streams to their common valid interval and shifting each view's annotation timestamps accordingly (alignment and integrity audits appear in Part~I of the supplementary material).}

\subsubsection{Identity Augmentation}
\hutnew{Real-world capture naturally concentrates on a limited set of human recorders. We therefore build a four-stage video identity-replacement pipeline (Fig.~\ref{fig:acquisition_pipelines}(a)) that broadens participant appearance diversity while strictly preserving original timing, audio, and interaction dynamics. Each augmented variant inherits its source recording's participant count, unique event duration, and dataset split, ensuring augmentation neither inflates duration totals nor leaks across partitions.}

\noindent\textbf{\hutnew{Reference editing and temporal localization.}} \hutnew{We anchor each source video to a single replacement identity image so appearance remains consistent across viewpoints and backgrounds. Specifically, we use a vision--language model (Gemini) to select keyframes depicting the target participant and an image-editing model (GPT Image) to transfer the replacement identity while preserving pose, bystanders, and scene layout, followed by automated and human fidelity checks. Next, we use Gemini with enrolled reference portraits of the original wearer to propose candidate target intervals in a coarse pass and refine exact entry and exit frames via denser boundary sampling (using faces, clothing, or visible body parts under partial views), placing cuts where the target is absent whenever possible to prevent identity jumps.}

\noindent\textbf{\hutnew{Boundary-conditioned transfer and reconstruction.}} \hutnew{Given localized intervals, we use a leading video-generation model to synthesize identity-replaced clips conditioned on the replacement identity image, edited scene references, and start/end boundary frames. Boundaries where the target is absent remain untouched, whereas active endpoints are edited with GPT Image; at internal splits within continuous appearances, adjacent clips share a common edited boundary frame for seamless transitions. Finally, we match each edited clip's duration and resolution to its source segment, reinsert it at the original timeline position with the original audio, and transfer source annotations only after verifying intact event timing, contacts, object continuity, and surrounding context.}

\subsection{\texorpdfstring{\final{Virtual Multiplayer Gameplay}}{Virtual Multiplayer Gameplay}}
\label{sec:virtual_collection}
While everyday human recordings capture natural embodied interactions, they cannot safely or systematically cover high-dynamic scenarios such as coordinated combat, aircraft operation, or explosions. \final{Our virtual gameplay pillar therefore contributes 335 annotated view-hours across four multiplayer titles, combining instrumented GTA~V sessions with curated public gameplay from Minecraft, Counter-Strike, and It Takes Two.}

\subsubsection{\texorpdfstring{\final{Instrumented GTA~V Collection}}{Instrumented GTA V Collection}}
\label{sec:gta_collection}
\final{To pair near-real open-world visuals with complete multi-agent supervision, we select GTA~V for instrumented self-collection.} GTA~V offers a visually realistic open world spanning urban and natural settings~\cite{mw2playingfordata}, whose breadth of character and motion assets is similarly evidenced by GTA-Human~\cite{mw2gtahuman}\final{, while a shared FiveM server~\cite{mw2fivem} enables synchronized server--client logging of player controls, metric camera poses, and shared world states that cannot be captured in real-world footage. Across approximately 50 two-player recording groups, we collect} 80 annotated view-hours of instrumented GTA~V gameplay.

\begin{figure}[t]
\centering
\includegraphics[width=\linewidth]{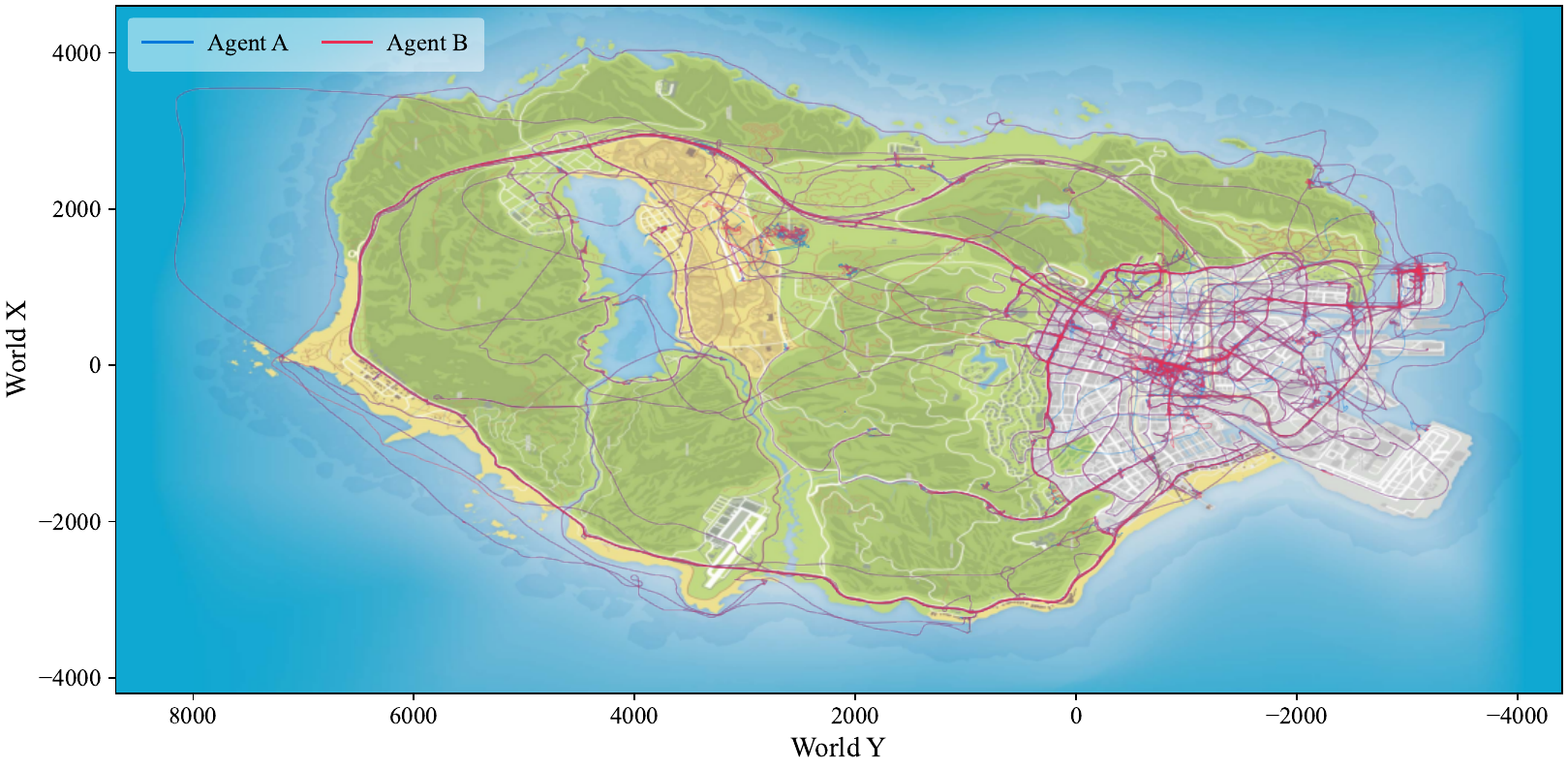}
\captionsetup{skip=4pt}
\caption{\textbf{Spatial coverage of the GTA~V recordings.} Blue and red trace the two players within each episode. Airborne motion is projected onto the ground plane. Basemap by Zslash/Flamm64 (GTA~V World Map).}
\label{fig:gta_trajectories}
\end{figure}

\noindent\textbf{\final{Server--client capture and spatial coverage.}} \hutnew{During each session, every client logs its player's first-person video, control inputs, camera parameters, and local state alongside frame timestamps and local clock references, while the server records shared player and entity states stamped with monotonic sample indices plus environment metadata (Fig.~\ref{fig:acquisition_pipelines}(b)).} \final{To broaden environmental diversity, recording routes are planned across urban and rural regions, concentrating in the city center and southern port while extending along inland and coastal island corridors (Fig.~\ref{fig:gta_trajectories}).}

\noindent\textbf{\final{Dual alignment and synchronized clip construction.}} \final{Because client controls share monotonic sample indices with server snapshots whereas local video frames carry only client clock timestamps, we align all modalities to the unified server timeline via two complementary mechanisms:} \hutnew{\emph{sample-index matching} binds each player's controls to the exact world snapshot while preserving participant identity, and \emph{clock mapping} estimates per-client offset and drift from paired calibration records to project frame timestamps onto server time and pair each frame with its nearest world state. Discarding windows with missing records, we extract paired clips over identical server-time intervals; across valid aligned episodes, the 95th-percentile cross-player timestamp discrepancy stays within 39.91--42.17~ms, well below our 60~ms tolerance (full timing audits appear in Part~I of the supplementary material).}

\begin{figure*}[t]
\centering
\includegraphics[width=0.96\textwidth]{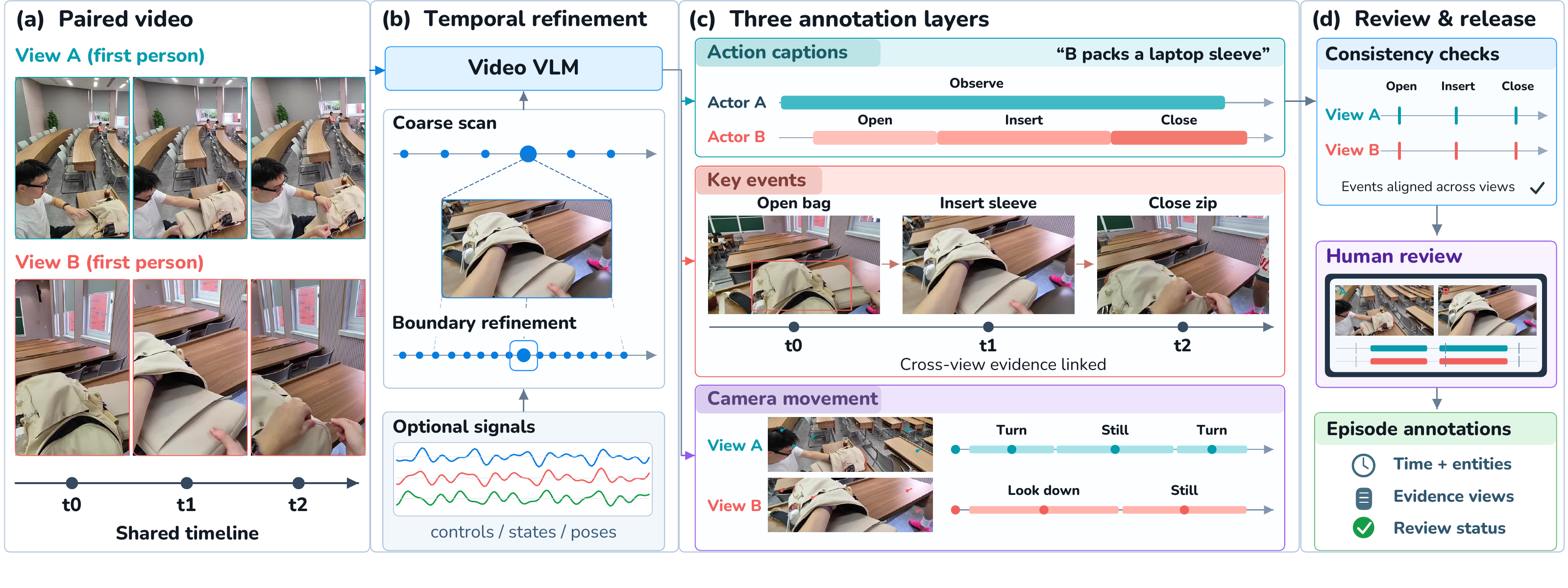}
\caption{\hutnew{\textbf{Temporal annotation of a participant packing a laptop sleeve.}} Action labels identify the participant, event labels locate changes such as the bag opening, and camera labels describe each wearer's viewpoint. Frames from each view provide evidence for the event time and its visibility to each wearer.}
\label{fig:temporal_annotation_pipeline}
\end{figure*}

\subsubsection{\texorpdfstring{\final{Curated Online Multiplayer Sources}}{Curated Online Multiplayer Sources}}
\label{sec:online_gameplay}
\hutnew{Expanding coverage across diverse game mechanics, visual styles, and camera conventions, we curate 255 annotated view-hours (80,053 view clips) from three public multiplayer titles: 100~view-hours (22,040 clips) from Minecraft, 100~view-hours (6,019 clips) from Counter-Strike, and 55~view-hours (51,994 clips) from It Takes Two.} \final{We process these heterogeneous public pools in two stages: source-specific paired-window alignment followed by VLM-assisted, diversity-guided filtering to balance per-title volume.}

\noindent\textbf{\final{Source adaptation and paired-window alignment.}} \hutnew{We draw Minecraft recordings from Solaris and two Polis-v1 releases (including the uniform-avatar fixed-skin variant)~\cite{mw2solaris,mw2polisv1,mw2polisfixedskins}, Counter-Strike from} \final{X-Ego-CS} \hutnew{and CounterStrike-1K (360p)~\cite{mw2xego,mw2counterstrike1k}, and It Takes Two from MultiWorldData~\cite{mw2multiworld}. Source-specific adapters parse each dataset's native structure to associate sessions, episodes, and player views, aligning streams via the strongest available timing signal: Counter-Strike streams map onto a shared round timeline through server round-start ticks and tick rates,} \final{Minecraft retains upstream paired episodes cross-checked against dual-view action timestamps when available, and It Takes Two extracts paired perspectives from upstream dual-view or split-screen recordings.} \hutnew{After verifying media integrity, candidate windows are admitted only when all required views span the interval, preserving source provenance, temporal bounds, and alignment metadata (upstream reuse terms are summarized in Part~I of the supplementary material).}

\noindent\textbf{\final{Diversity-guided filtering via visual attribute tagging.}} \final{Because raw upstream releases are large, noisy, and skewed toward repetitive maps or scenes, we tag candidate windows with shared cross-game attributes to filter for environmental and visual diversity while balancing data volume across games.} \hutnew{Using each window's temporal alignment, we sample synchronized frames across views tagged with view IDs and timestamps, and use a vision--language model (VLM) to label environment type (e.g., natural terrain, underground spaces, urban exteriors, building interiors, or industrial sites), lighting, weather, and character appearance strictly from visible multi-view evidence.} \final{Combined with game-specific metadata (e.g., map names and scenario types), these scene and appearance labels guide stratified selection to prune redundant segments and preserve balanced, diverse coverage per title. During tagging, upstream metadata take precedence and visually inferred appearances retain their supporting view ID and timestamp (e.g., a partner visible to player~A in paired first-person Minecraft informs player~B's appearance, whereas unattributed split-screen panels in It Takes Two remain marked as unknown). The resulting balanced, diverse windows then enter the unified episode pipeline in Section~\ref{sec:dataset_unified}.}

\begin{figure*}[t]
    \centering
    \includegraphics[width=0.96\textwidth]{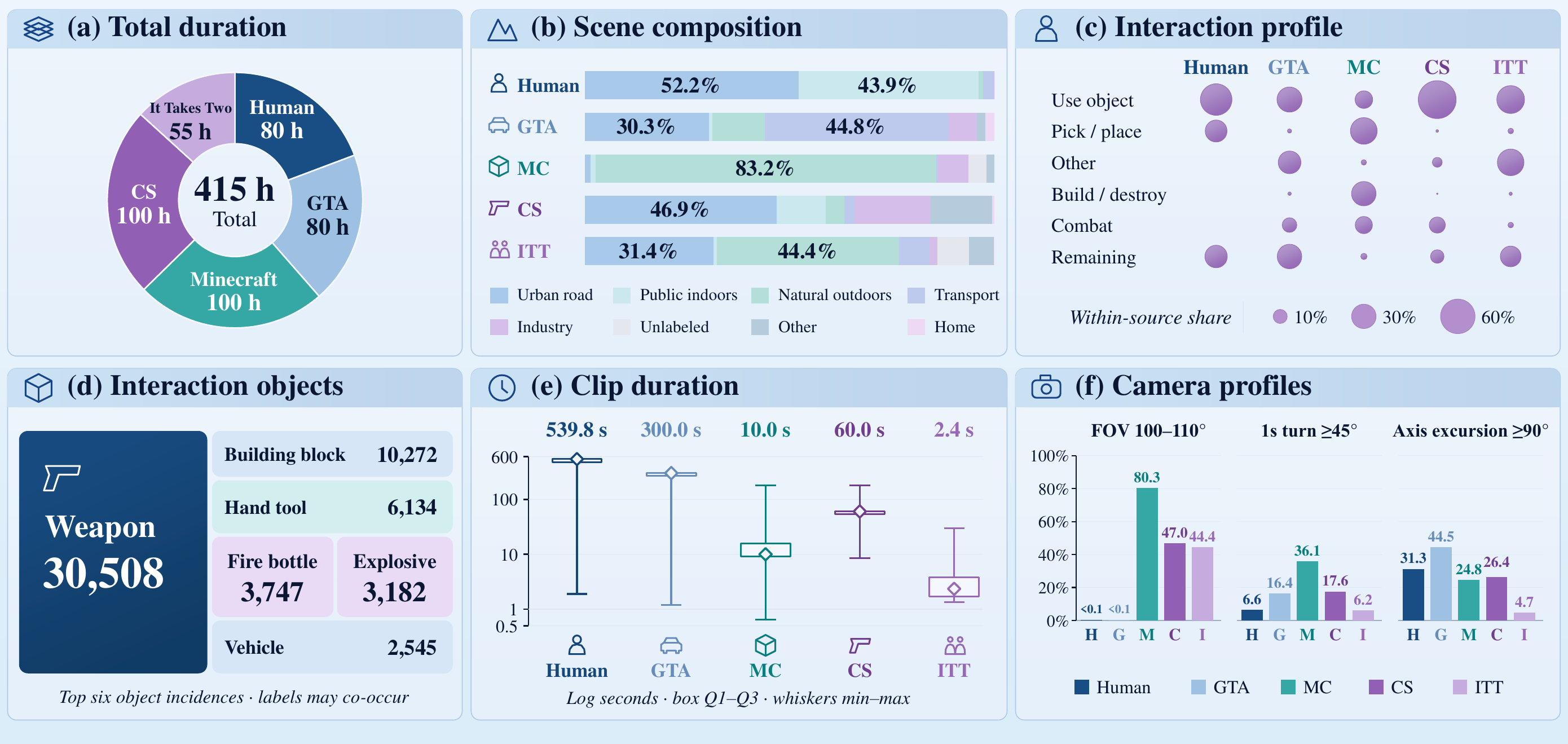}

    \caption{\textbf{Video inventory and annotation coverage.}
    (a) Annotated video duration by source, totaling 415 view-hours. (b) Scene shares by annotated duration across the full corpus annotations.
    (c) Action families among quality-filtered (valid) interactions. (d) Object counts, allowing co-occurrence.
    (e) Per-pair representative (reference-view) clip durations on a log scale. Boxes show quartiles, whiskers the range, and diamonds the median.
    (f) Camera profiles use estimated tracks. Field of view and heading change from the initial optical axis are weighted by frames, and one-second turns by valid frame pairs. Abbreviations: MC (Minecraft), CS (Counter-Strike), ITT (It Takes Two); in (f), H, G, M, C, and I denote Human, GTA~V, MC, CS, and ITT, respectively.}

    \label{fig:coworld_statistics}
\end{figure*}

\subsection{Unified Episode Representation and Temporal Annotation}
\label{sec:dataset_unified}
\hutnew{Unifying all five heterogeneous sources (415~view-hours) for joint training and evaluation requires a common data interface. We therefore standardize every paired recording into a unified episode schema paired with three-layer temporal annotations on a shared timeline (Fig.~\ref{fig:temporal_annotation_pipeline}).}

\subsubsection{Episode Representation and Processing}
\noindent\textbf{Common episode format.} We represent an episode as
\begin{equation}
\mathcal{E}=\bigl(d,\tau,\mathcal{O},\mathcal{A},\mathcal{S},
\mathcal{L},\mathcal{M},\mathcal{P}\bigr),
\end{equation}
where $d$ is the domain, $\tau$ is the shared timeline, $\mathcal{O}$ contains participant-associated observations, $\mathcal{A}$ contains recorded controls when available, $\mathcal{S}$ contains state traces, $\mathcal{L}$ contains annotations, $\mathcal{M}$ records availability and validity, and $\mathcal{P}$ records provenance. \hutnew{Crucially, participant and view identifiers are decoupled to support varying camera-to-agent assignments, and the availability mask $\mathcal{M}$ explicitly separates missing control modalities from recorded zero-input (no-op) actions.}

\noindent\textbf{\hutnew{Leakage-free splitting and quality filtering.}} \hutnew{Dataset splits are assigned at the recording-group level prior to clip sampling, ensuring that both views, neighboring windows, and identity-augmented variants of any episode stay within one partition. Automated quality checks filter out technical defects such as corrupted frames, missing paired intervals, timestamp discontinuities, and severe blur, while deliberately retaining natural waiting, occlusion, failed attempts, and ordinary head movements that are integral to realistic multi-agent dynamics.}

\subsubsection{Temporal Action, Event, and Camera Annotation}
\label{sec:temporal_annotation}
\hutnew{Disentangling actor behavior from shared scene changes and viewpoint motion, $\mathcal{L}$ structures temporal supervision into three synchronized layers sharing episode participant and view IDs (Fig.~\ref{fig:temporal_annotation_pipeline}), derived by scanning each view with a VLM at 2~FPS (overlapping windows on longer clips, bracketing transitions within 0.5~s). This separation allows a wearer to glance downward while a partner hands over an object without conflating camera motion with body action, while keeping visually inferred labels in $\mathcal{L}$ distinct from raw simulator controls in $\mathcal{A}$.}

\noindent\textbf{Participant-grounded action captions.} Each action record logs temporal bounds, identifiable actor and target IDs, an action label, a visible-outcome caption, and supporting view references. In \emph{participant~A hands a box to participant~B}, reaching and receiving map to their respective actors when visible, and simultaneous actions may overlap. \hutnew{All captions remain strictly grounded in visual evidence, preserving waiting and failed attempts without inferring hidden intent; recorded controls corroborate attempted inputs, whereas visible state changes confirm completion.}

\noindent\textbf{Key-event localization.} Event annotations mark consequential shared-scene changes (e.g., first object contact, completed handovers, door openings, vehicle entry, or joint-activity boundaries), recording event type, entities, visible before/after change, and evidence frames. \hutnew{Crisp transitions receive point timestamps while gradual or occluded transitions receive bounded intervals. Cross-view event proposals share a common ID only when timing and entity evidence agree, and per-view visibility is tracked independently so an event observed by one participant is never assumed visible to the other.}

\noindent\textbf{Per-view camera movement.} Per-view labels cover translation, rotation, stationary periods, and shake, allowing translation and rotation to co-occur within an action; separating camera labels from body actions accommodates cases such as a stationary participant turning to look at a partner. \hutnew{Available pose tracks supply relative translation and rotation directly, while uncalibrated streams derive camera direction from background motion (reporting metric speed only for calibrated sources).}

\subsection{Dataset Statistics and Analysis}
\label{sec:dataset_analysis}
Having established the five sources and unified annotation schema, we summarize the empirical composition of \dataset in Fig.~\ref{fig:coworld_statistics}. Scene and interaction distributions reflect the full five-source corpus annotations (90,620 valid machine-generated interaction labels across 11 interaction families and 54,096 scene intervals covering 2,200 distinct scene labels), while the human subset comprises 310 recording pairs (620 streams). Full source inventories, paired-record relation audits, and the GTA~V timing audit are reported in Part~I of the supplementary material.

\subsubsection{Annotation, Scene, and Interaction Coverage}
Across the 415 annotated view-hours, the four games contribute 335 view-hours alongside 80 from real-world human recordings (Fig.~\ref{fig:coworld_statistics}(a)). These sources occupy sharply complementary environments (panel~(b)): urban roads and public interiors account for nearly all annotated human footage (52.2\% and 43.9\%), whereas natural outdoor landscapes dominate Minecraft (83.2\%) and transport scenes form the largest share in GTA~V (44.8\%), underscoring why combining real and virtual domains broadens environmental coverage.

\begin{figure*}[t]
\centering
\includegraphics[width=0.96\linewidth]{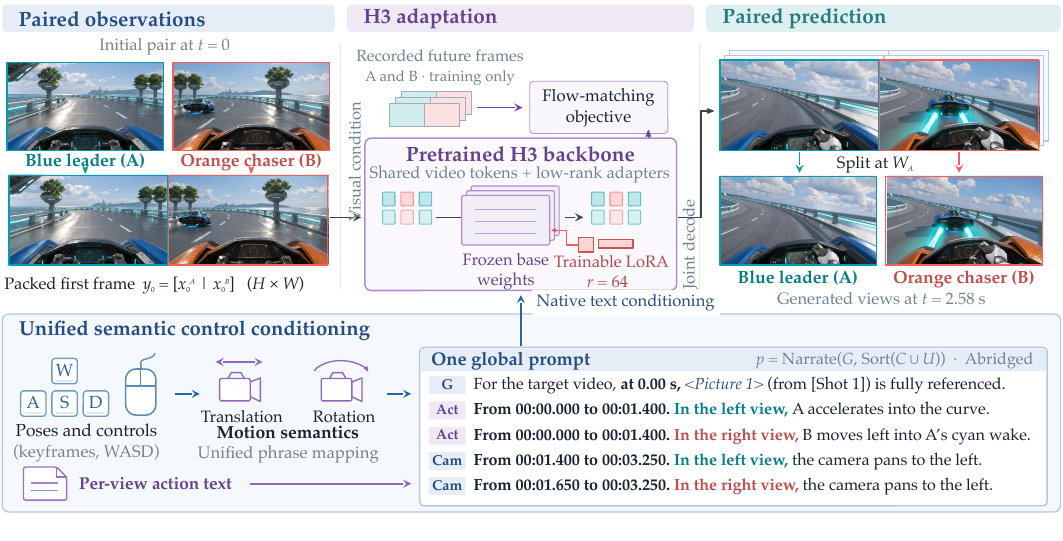}
\caption{\textbf{CoWorld Model for paired-view prediction.} MiniMax-H3 receives the initial views side by side and one prompt combining a scene header (G), participant actions (Act), and camera motions (Cam) on a shared timeline. During training, subsequent frames from both recordings are paired at each timestamp to supervise the LoRA updates. In \emph{Catching a hovercar in its blue slipstream}, the prediction at 2.58\,s shows the bend ahead from the blue leader's cockpit and the leader's twin cyan trails from the orange follower's cockpit.}
\label{fig:method}
\end{figure*}

\noindent\textbf{Interactions and objects.} \hutnew{Real-world multi-agent collaboration predominantly centers on shared objects rather than direct person-to-person contact: across the 310 human recording pairs, 187 of 4,336 valid interaction labels (4.3\%) directly link both wearers, whereas the majority describe one participant manipulating an object while both cameras observe the evolving activity.} Similarly, object use is the largest named action family in GTA~V, Counter-Strike, and It Takes Two, whereas pick/place and building/destruction predominate among named actions in Minecraft (Fig.~\ref{fig:coworld_statistics}(c)). Across the full corpus annotations, weapons constitute the most frequent object category in panel~(d) (30,508 incidences), where a single interaction label may reference multiple co-occurring objects.

\subsubsection{Temporal Extent and Camera Variation}
\noindent\textbf{Clip duration.} Measuring one representative view per pair (reference-view duration) to avoid double-counting, clip lengths span more than two orders of magnitude across sources (Fig.~\ref{fig:coworld_statistics}(e)), from medians of roughly nine minutes in human recordings and five minutes in GTA~V down to 2.4~seconds in exported It Takes Two clips. Rather than reflecting intrinsic differences in interaction length, this spread stems from upstream segmentation policies: a continuous human or GTA~V recording can contain many sequential interactions, whereas an exported game clip may capture only part of one.

\noindent\textbf{Camera profiles.} Viewpoint dynamics vary substantially across domains (Fig.~\ref{fig:coworld_statistics}(f)). Minecraft combines a wide field of view (80.3\% of frames in the $100^\circ$--$110^\circ$ horizontal bin) with the highest rate of rapid one-second turns ($\ge 45^\circ$ in 36.1\% of valid one-second intervals); Counter-Strike exhibits fewer sharp turns (17.6\%) but a comparable heading excursion ($\ge 90^\circ$ from the initial optical axis in 26.4\% vs.\ 24.8\% of frames), whereas It Takes Two shows the mildest rotation on both measures (6.2\% and 4.7\%). By contrast, human and GTA~V footage exhibit narrower fields of view ($<0.1\%$ in the $100^\circ$--$110^\circ$ bin) yet frequent large heading excursions (31.3\% and 44.5\%). \hutnew{All five profiles in Fig.~\ref{fig:coworld_statistics}(f) are evaluated under a unified camera-estimation pipeline for consistent cross-source comparison.} Together, these contrasting scenes, temporal horizons, and camera dynamics motivate the unified joint-view representation and conditioning design introduced next in Section~\ref{sec:method}.

%% file: secs/4_method.tex
\section{CoWorld Model}
\label{sec:method}
We propose \textbf{CoWorld Model}, a unified multi-agent world modeling framework built upon the pretrained MiniMax-H3 video generator (Fig.~\ref{fig:method}; details in Part~II of the supplementary material). Given paired initial observations $(x_0^A, x_0^B)$ and optional timed action or camera instructions, the model jointly synthesizes synchronized multi-view continuations $(\widehat{x}_{0:T-1}^A, \widehat{x}_{0:T-1}^B)$ across real and virtual environments. Our design centers on two core components that preserve the backbone's pretrained capabilities without introducing bespoke auxiliary modules: (1)~\textbf{synchronized joint-view packing}, which arranges both streams side by side on one timeline so native spatiotemporal self-attention directly enforces cross-view coherence; and (2)~\textbf{unified semantic control conditioning}, which serializes heterogeneous trajectories and controls into a single storyboard-like prompt processed by H3's native text pathway, facilitating stable optimization and zero-shot transfer to unseen games and embodied tasks.

\subsection{Synchronized Joint-View Representation}
\label{sec:joint_view}
Existing multi-agent world models typically process each viewpoint in a separate branch coupled via newly initialized cross-view attention, communication, or shared-state modules~\cite{mw2solaris,mw2gammaworld,mw2multics,mw2mass}. Because these added pathways sit outside the pretrained backbone's native architecture, they underutilize pretrained spatiotemporal priors and complicate optimization. Instead, we pack both synchronized views side by side onto one composite canvas, keeping the pretrained transformer intact so native spatiotemporal self-attention enables dense, unobstructed cross-view interaction across every layer.

Formally, at each shared timestamp $t$ within the two streams' common valid interval, we resize and pad each view $x_t^i\in\mathbb{R}^{H\times W_i\times 3}$ ($i\in\{A,B\}$) to a common height $H$ while preserving its field of view, then concatenate both panels along the horizontal axis into a canvas of width $W=W_A+W_B$:
\begin{equation}
 y_t=\mathcal{P}(x_t^A,x_t^B)
 =\begin{bmatrix}x_t^A&x_t^B\end{bmatrix}
 \in\mathbb{R}^{H\times W\times 3}.
 \label{eq:packing}
\end{equation}
Stacking $Y=(y_0,\ldots,y_{T-1})$ with view~A fixed to the left panel and view~B to the right yields one composite training sample measured from the initial pair, establishing a constant column boundary $W_A$ for exact view separation during inference.

\subsection{Unified Semantic Control Conditioning}
Spanning real-world recordings and diverse games exposes severe control heterogeneity, from discrete keystrokes and continuous simulator states to uninstrumented wearable footage. Binding generation to domain-specific action encoders, explicit camera-geometry branches, or custom temporal-latent routing~\cite{mw2matrixgame,mw2solarwm,h3world} locks conditioning to one interface and introduces unfamiliar signal pathways that degrade pretrained visual priors. Our key insight is to serialize all heterogeneous trajectories and controls into a unified storyboard-like text narrative matching H3's native prompt-following prior, preventing visual collapse while letting one interface govern diverse real and virtual worlds (validated in Section~\ref{sec:gta_architecture}, Table~\ref{tab:gta_architecture}).

\noindent\textbf{Camera-motion translation.} Rather than decoding game-specific keybinds directly during training, we compute each view's egocentric angular velocity in its local camera frame from adjacent valid estimated pose keyframes. Given consecutive camera-to-world rotations $R_i, R_{i+1}$ separated by $\Delta t$, we compute the local angular velocity vector $\omega_i = \log(R_i^\top R_{i+1})/\Delta t$ via the axis--angle logarithm to extract signed local yaw and pitch rates, mapping them onto the clip timeline as standardized phrases matching H3's pretrained prompt style (\emph{pans to the left/right}, \emph{tilts up/downward}). Crucially, only intervals passing speed, axis-dominance, duration, and directional-consistency thresholds are emitted; omitting low-confidence or sub-threshold segments rather than labeling them stationary ensures missing pose estimates are never conflated with a fixed camera (per-source pose details, thresholds, and phrasing rules appear in Part~II of the supplementary material). At inference, user commands map directly to this same phrase vocabulary.

\begin{table*}[!t]
\centering\footnotesize
\caption{\textbf{Four-model evaluation across five source categories.} Within each source, all four models use the same set of test pairs. Motion metrics compare generated and reference flow over the first 1.25 seconds at 8 FPS and $320\times256$ pixels, averaging both views. Average is the equal-weight mean over the five sources. Within each group, \textbf{bold} and \underline{underlining} mark the best and second-best values before rounding.}
\label{tab:main_results}
\setlength{\tabcolsep}{3pt}
\renewcommand{\arraystretch}{1.12}
\begin{tabularx}{\textwidth}{ll*{8}{Y}}
\toprule
\multirow{2}{*}{\textbf{Source}} & \multirow{2}{*}{\textbf{Method}} & \multicolumn{3}{c}{\textbf{Visual quality}} & \multicolumn{2}{c}{\textbf{Cross-view consistency}} & \multicolumn{3}{c}{\textbf{Motion}}\\
\cmidrule(lr){3-5}\cmidrule(lr){6-7}\cmidrule(lr){8-10}
 & & DOVER$\uparrow$ & AES$\uparrow$ & VS2$\uparrow$ & CVC$\uparrow$ & SEC$\uparrow$ & AAE$\downarrow$ & MagError$\downarrow$ & DirAcc$\uparrow$\\
\midrule
\multirow{4}{*}{Real world} & $\gamma$-World & 0.471 & \textbf{4.46} & 18.00 & \underline{0.784} & \underline{0.762} & \underline{75.283} & 3.396 & 0.013\\
 & MultiWorld & \underline{0.545} & 4.12 & \underline{18.39} & 0.768 & 0.751 & 81.357 & \textbf{0.940} & \underline{0.324}\\
 & Solaris & 0.434 & 4.37 & 14.33 & 0.783 & 0.715 & 83.997 & 2.718 & 0.020\\
\rowcolor{cwTableOurs}
 & \textbf{CoWorld Model} & \textbf{0.665} & \underline{4.37} & \textbf{18.68} & \textbf{0.818} & \textbf{0.804} & \textbf{63.319} & \underline{0.979} & \textbf{0.452}\\
\specialrule{0.3pt}{1.5pt}{1.5pt}
\multirow{4}{*}{GTA} & $\gamma$-World & 0.348 & \underline{4.89} & \underline{12.41} & \underline{0.871} & \underline{0.853} & \underline{72.651} & 3.211 & 0.047\\
 & MultiWorld & \underline{0.418} & 4.89 & \textbf{13.35} & 0.867 & 0.851 & 77.350 & \underline{1.308} & \underline{0.283}\\
 & Solaris & 0.329 & 4.70 & 11.29 & 0.841 & 0.799 & 74.310 & 2.929 & 0.063\\
\rowcolor{cwTableOurs}
 & \textbf{CoWorld Model} & \textbf{0.509} & \textbf{5.07} & 11.88 & \textbf{0.926} & \textbf{0.910} & \textbf{68.596} & \textbf{1.149} & \textbf{0.420}\\
\specialrule{0.3pt}{1.5pt}{1.5pt}
\multirow{4}{*}{Minecraft} & $\gamma$-World & 0.282 & \underline{4.66} & 12.00 & 0.891 & 0.881 & \textbf{54.655} & 2.641 & 0.141\\
 & MultiWorld & \textbf{0.345} & 4.28 & \textbf{13.32} & 0.838 & 0.808 & 82.929 & \underline{2.058} & \underline{0.272}\\
 & Solaris & \underline{0.306} & 4.57 & 10.51 & \underline{0.907} & \underline{0.896} & \underline{61.077} & 2.485 & 0.165\\
\rowcolor{cwTableOurs}
 & \textbf{CoWorld Model} & 0.294 & \textbf{4.77} & \underline{12.37} & \textbf{0.946} & \textbf{0.930} & 62.438 & \textbf{1.957} & \textbf{0.311}\\
\specialrule{0.3pt}{1.5pt}{1.5pt}
\multirow{4}{*}{Counter-Strike} & $\gamma$-World & 0.336 & 4.45 & 11.85 & 0.830 & 0.795 & \underline{61.452} & 1.339 & 0.442\\
 & MultiWorld & \underline{0.350} & 4.26 & \textbf{12.57} & 0.805 & 0.789 & 68.273 & \textbf{0.732} & \textbf{0.561}\\
 & Solaris & 0.301 & \underline{4.56} & 10.66 & \underline{0.852} & \underline{0.802} & \textbf{60.388} & 1.642 & 0.429\\
\rowcolor{cwTableOurs}
 & \textbf{CoWorld Model} & \textbf{0.427} & \textbf{5.20} & \underline{12.41} & \textbf{0.877} & \textbf{0.853} & 66.804 & \underline{0.897} & \underline{0.515}\\
\specialrule{0.3pt}{1.5pt}{1.5pt}
\multirow{4}{*}{It Takes Two} & $\gamma$-World & 0.216 & 4.97 & \underline{13.04} & 0.835 & 0.812 & \textbf{49.879} & 2.206 & 0.112\\
 & MultiWorld & \underline{0.282} & 4.86 & \textbf{14.18} & 0.836 & 0.813 & 65.884 & \underline{1.190} & \underline{0.453}\\
 & Solaris & 0.219 & \underline{5.05} & 10.97 & \underline{0.870} & \underline{0.821} & \underline{50.782} & 2.290 & 0.075\\
\rowcolor{cwTableOurs}
 & \textbf{CoWorld Model} & \textbf{0.313} & \textbf{5.61} & 12.65 & \textbf{0.888} & \textbf{0.868} & 54.859 & \textbf{0.966} & \textbf{0.520}\\
\specialrule{1.2pt}{2pt}{2pt}
\multirow{4}{*}{Average} & $\gamma$-World & 0.331 & \underline{4.69} & 13.46 & 0.842 & \underline{0.821} & \textbf{62.784} & 2.559 & 0.151\\
 & MultiWorld & \underline{0.388} & 4.48 & \textbf{14.36} & 0.823 & 0.802 & 75.159 & \underline{1.246} & \underline{0.379}\\
 & Solaris & 0.318 & 4.65 & 11.55 & \underline{0.851} & 0.807 & 66.111 & 2.413 & 0.150\\
\rowcolor{cwTableOurs}
 & \textbf{CoWorld Model} & \textbf{0.442} & \textbf{5.01} & \underline{13.60} & \textbf{0.891} & \textbf{0.873} & \underline{63.203} & \textbf{1.190} & \textbf{0.444}\\
\bottomrule
\end{tabularx}
\end{table*}

\noindent\textbf{Action grounding and prompt assembly.} To bind each instruction to its target panel from Section~\ref{sec:joint_view}, we prefix every camera-motion phrase and participant action with ``\emph{In the left view, \ldots}'' (view~A) or ``\emph{In the right view, \ldots}'' (view~B), paired with start and end timestamps relative to $t=0$. Combining the timestamped camera entries $\mathcal{C}=\{(I_j^{\rm cam}, m_j^A, m_j^B)\}$ with per-view actions $\mathcal{U}=\{(I_\ell^{\rm act}, v_\ell, e_\ell)\}$ ($v_\ell\in\{A,B\}$, keeping single-view and overlapping dual-view actions distinct) and a brief header $G$ anchoring the packed first frame at $t=0$, we sort all events chronologically into one global prompt:
\begin{equation}
 p=\operatorname{Narrate}\!\left(G,\;\operatorname{Sort}\bigl(\mathcal{C}\cup\mathcal{U}\bigr)\right).
 \label{eq:paired_prompt}
\end{equation}
As illustrated by the hovercar sequence in Fig.~\ref{fig:method}, view-tagged action and camera spans direct the orange follower into the blue leader's slipstream while banking the leader's left-panel cockpit into the bend just ahead of the follower's right-panel view. Training prompts preserve the separate time spans of camera and action annotations, whereas inference accepts user-specified action and camera schedules in the same format (exact formatting rules and a training excerpt appear in Part~II of the supplementary material).

\subsection{Joint Training and Inference}
\noindent\textbf{Parameter-efficient adaptation.} To adapt the pretrained MiniMax-H3 backbone to paired video while preserving its native visual and text-conditioning priors, we freeze the pretrained weights $\theta_0$ and insert low-rank adaptation (LoRA)~\cite{mw2lora} updates $\Delta\theta$. Encoding the packed sequence into the frozen variational autoencoder (VAE) latent $z=\operatorname{Enc}_{\rm VAE}(Y)$, we optimize H3's native classifier-free guidance (CFG)-aware flow-matching objective:
\begin{equation}
 \mathcal{L}_{\rm joint}(\Delta\theta)=
 \mathbb{E}_{\mathcal{E}\sim\mathcal{D}}
 \left[\ell_{\rm H3}\bigl(\theta_0+\Delta\theta;z,c(\mathcal{E})\bigr)\right],
\end{equation}
where $c(\mathcal{E})$ bundles the packed initial frame $y_0$ with the unified semantic control prompt $p$. Because both panels occupy disjoint spatial regions of $z$, this single objective jointly supervises per-view fidelity and cross-view consistency through shared spatiotemporal self-attention without auxiliary alignment losses (training schedule and hyperparameters appear in Section~\ref{sec:experiment_setup}).

\noindent\textbf{Joint prediction and view recovery.} At inference, H3 synthesizes one composite rollout $\widehat{Y}$ conditioned on the initial pair $y_0$ and any user-provided semantic control prompt. Using the initial left-panel width $W_A$, we recover both streams by column slicing:
\begin{equation}
 \widehat{x}_t^A=\widehat{y}_t[:,0:W_A,:],\qquad
 \widehat{x}_t^B=\widehat{y}_t[:,W_A:W,:].
\end{equation}
Holding the column boundary $W_A$ fixed across all timesteps preserves each stream's initial camera assignment and aspect ratio, including when $W_A\neq W_B$.

%% file: secs/5_experiments.tex
\section{Experiments}
\label{sec:experiments}
\label{sec:benchmark}

\subsection{Experimental Settings}
\label{sec:experiment_setup}
\noindent\textbf{Implementation details.} Following Section~\ref{sec:method}, we adapt the frozen MiniMax-H3 Base backbone with LoRA ($r=64$, $\alpha=64$; 345.9M trainable parameters) jointly on 1,085 five-source paired clips (158 frames at 24\,FPS, 736\,px height). We train for 100 updates using AdamW (learning rate $1\times 10^{-5}$, batch size 16) in BF16 precision on $8\times$ H200 GPUs, and evaluate the shared \final{step-100} checkpoint with 30-step Euler sampling (full hyperparameters and runtime appear in Part~II of the supplementary material).

\noindent\textbf{Baselines and test benchmark.} All methods are evaluated on 250 paired clips (50 per source across real-world human recordings, GTA~V, Minecraft, Counter-Strike, and It Takes Two), averaged within each source and weighted equally across the five sources. We compare against three state-of-the-art multiplayer world models: (1)~\textbf{Solaris}~\cite{mw2solaris}, a two-player Minecraft world model; (2)~\textbf{$\gamma$-World}~\cite{mw2gammaworld}, a generative multi-agent world model; and (3)~\textbf{MultiWorld}~\cite{mw2multiworld}, a scalable multi-agent multi-view video world model. All systems predict paired continuations from identical initial frame pairs.

\noindent\textbf{Metrics.} Following SolarRenderer~\cite{mw2solarrenderer}, we report eight metrics across three dimensions (formulations in Part~III of the supplementary material). For \emph{visual quality and text alignment}, we use DOVER~\cite{mw2dover} for perceptual video quality, CLIP-based AES~\cite{mw2clip} for aesthetics, and VS2 for alignment with a shared evaluation caption. For \emph{cross-view consistency}, we compute framewise Cross-View Consistency (CVC) and clip-level Semantic Episode Consistency (SEC) via CLIP embeddings across both views. For \emph{motion fidelity}, we compare RAFT~\cite{mw2raft} optical flow over the first 1.25\,s against the recorded continuation via Average Angular Error (AAE), Motion Magnitude Error (MagError), and active-region Direction Accuracy (DirAcc).

\subsection{Comparison with Multiplayer World Models}
\label{sec:joint_prediction}
\begin{figure*}[!t]
\centering
\includegraphics[width=0.90\textwidth]{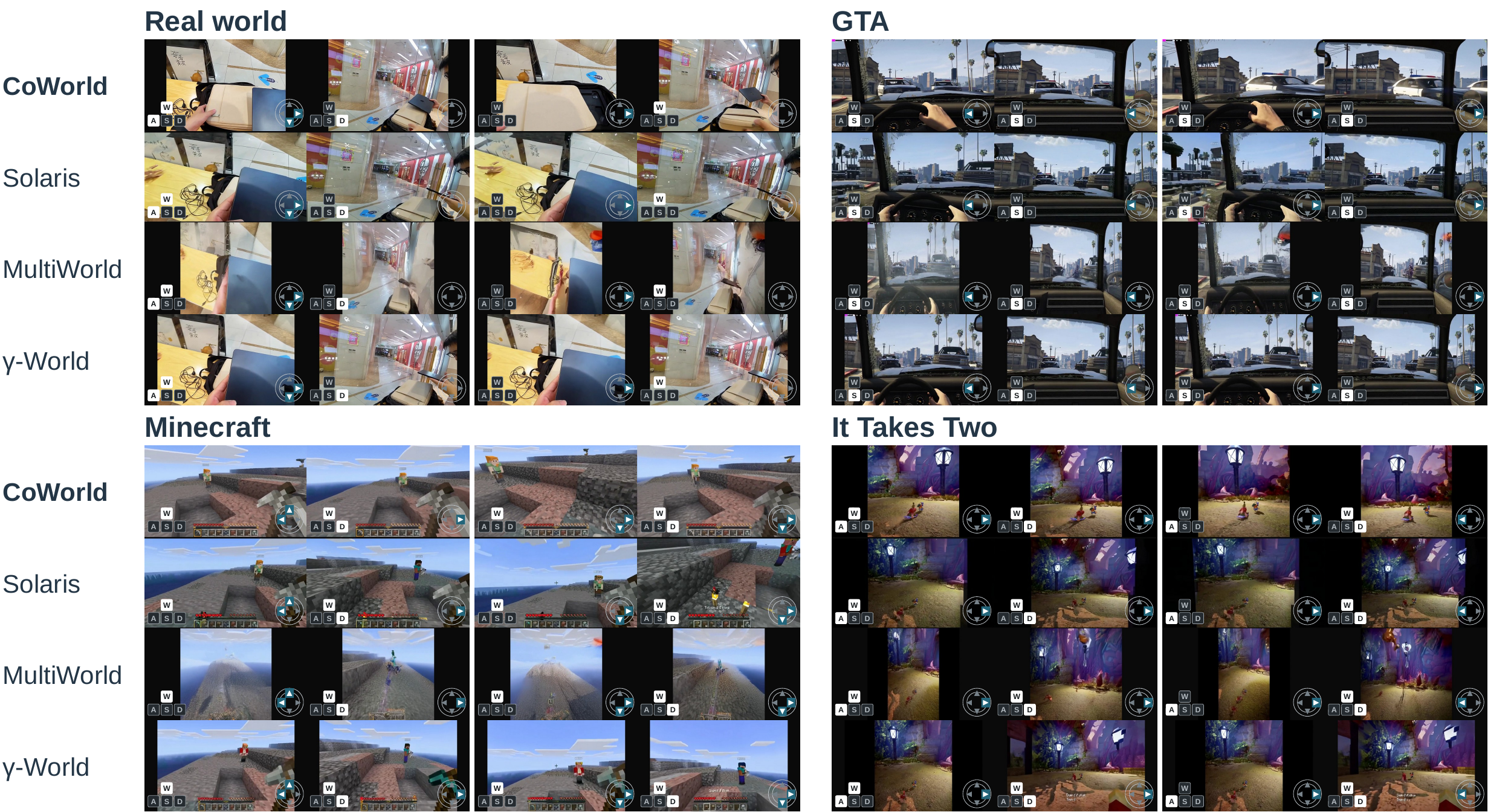}
\caption{\hutnew{\textbf{Qualitative comparison with state-of-the-art multiplayer world models.} All models predict paired continuations from identical initial frames, shown at 0.75 and 1.25\,s.} Participants A and B occupy the left and right panels at each timestamp. Key overlays encode translation (WASD) and rotation (arrows) from the source cameras; for the human pair, camera motion is estimated separately from each wearer's recording.}
\label{fig:indomain_comparison}
\end{figure*}

\begin{figure*}[!t]
\centering
\includegraphics[width=0.90\textwidth]{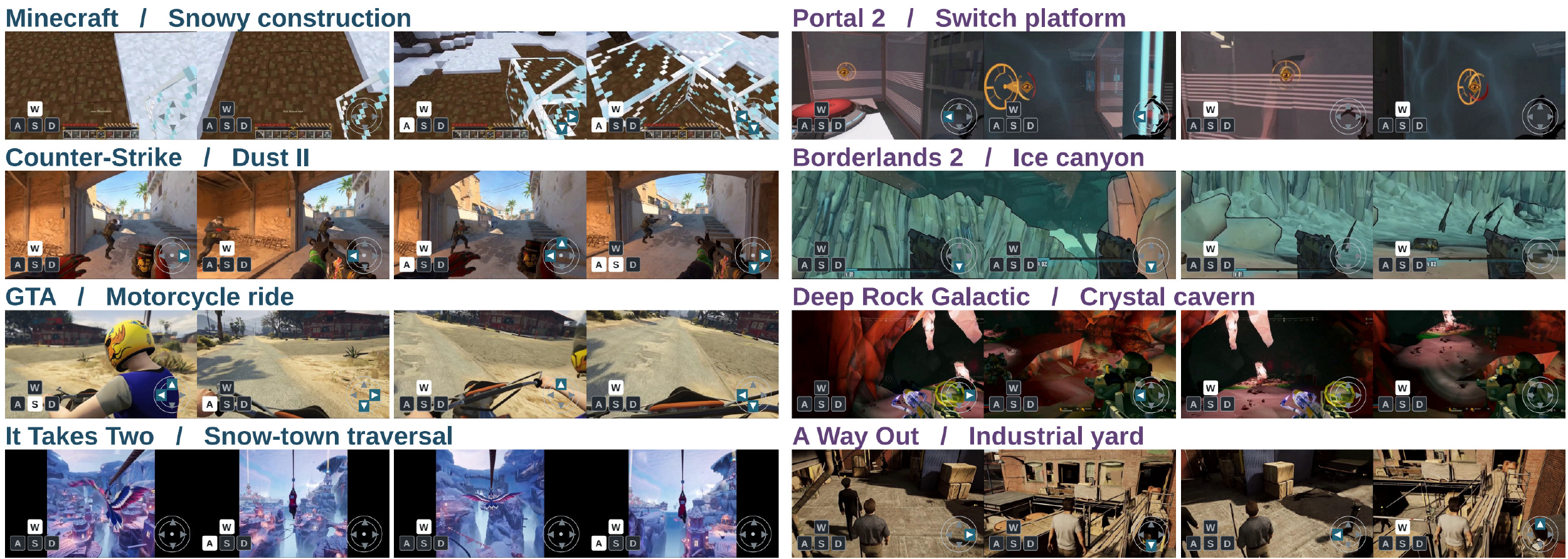}
\caption{\hutnew{\textbf{Camera-conditioned generation across four games in \dataset (left) and four unseen titles (right).}} Each scene is shown at two timestamps. Keys and arrows indicate per-view translation and rotation from recorded camera tracks (left) or timed camera instructions (right).}
\label{fig:id_ood_compact}
\end{figure*}

\noindent\textbf{Quantitative comparison.} Table~\ref{tab:main_results} summarizes the five-source evaluation. CoWorld Model ranks first on six of the eight averaged metrics and second on the remaining two. Most notably, it achieves the highest cross-view consistency on every source, raising five-source average CVC to 0.891 (vs.\ 0.851 for Solaris) and SEC to 0.873 (vs.\ 0.821 for $\gamma$-World), while delivering substantial visual gains (DOVER 0.442, +0.054 over MultiWorld; AES 5.01, +0.32 over $\gamma$-World) and the best motion magnitude (MagError 1.190) and direction accuracy (DirAcc 0.444, +0.065 over MultiWorld). In contrast, competing models exhibit clear failure modes: $\gamma$-World's marginally lower AAE (62.784 vs.\ 63.203) stems from largely static outputs, as evidenced by its high MagError (2.559) and collapsed DirAcc (0.151); Solaris similarly shows weak motion responsiveness (DirAcc 0.150) and low video quality (DOVER 0.318); and MultiWorld, despite strong text alignment (VS2 14.36) and Counter-Strike motion, records the lowest cross-view consistency overall (CVC 0.823, SEC 0.802). Together, these results validate that side-by-side view packing leverages native spatiotemporal self-attention for cross-view coherence, while unified semantic control conditioning drives responsive dynamics across real and virtual worlds.

\noindent\textbf{Qualitative comparison.} Figure~\ref{fig:indomain_comparison} shows qualitative comparisons on human recordings and three game domains. In the real-world interaction (top-left), $\gamma$-World and Solaris keep both wearers' views nearly static despite active manipulation, while MultiWorld introduces visual artifacts and view mismatch. In contrast, CoWorld Model synthesizes coherent motion across both cameras, moving the dark device out of A's foreground while keeping it visible in hand from B's view. Across GTA~V, Minecraft, and It Takes Two, baselines suffer from blur, geometric drift, or static frames, whereas CoWorld Model preserves sharp scene geometry, accurate camera response to overlaid controls, and synchronized multi-view layout (extended 6\,s rollouts in Part~V of the supplementary material).

\begin{figure*}[!t]
\centering
\includegraphics[width=0.90\textwidth]{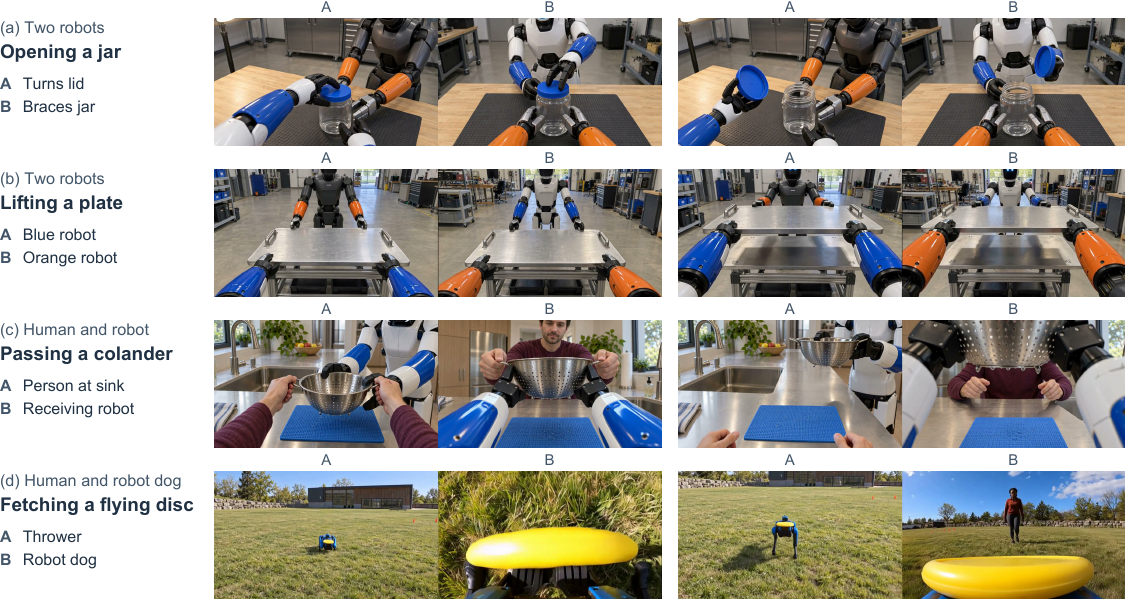}
\caption{\hutnew{\textbf{Zero-shot multi-view generation for embodied interaction.} Paired continuations are generated from initial frames and timed task instructions using the} \final{step-100} \hutnew{adapter.} Each row shows an earlier and a later view pair (A, B). Rows (a)--(c) depict dual-agent jar opening, steel-plate lifting, and human--robot colander handoff. \final{Row (d) shows a robot dog retrieving a flying disc at 4 and 6\,s, from the thrower's viewpoint (A) and the dog's front camera (B).}}
\label{fig:robotics_transfer}
\end{figure*}

\subsection{Generalization Across Game Environments}
\label{sec:qualitative_capabilities}
To evaluate cross-domain camera control and zero-shot generalization, we apply the same \final{step-100} checkpoint across eight game environments spanning diverse visual styles, lighting, and camera conventions (Fig.~\ref{fig:id_ood_compact}): four in-domain titles driven by recorded tracks (left) and four unseen titles driven by timed camera instructions (right).

Across both regimes, CoWorld Model executes per-view schedules while maintaining coherent 3D geometry. Notably, identical commands do not collapse views into duplicate imagery: in unseen Portal~2, instructing both cameras to pan left and advance shifts the red floor switch out of A's view as the glass partition enters, while B retains the orange wall marking, preserving distinct lines of sight. Conversely, in the GTA~V motorcycle sequence, A turns toward the road that B already sees, naturally converging onto a shared roadway. Across the remaining unseen titles, the model preserves stylized canyon geometry in Borderlands~2, subterranean lighting in Deep Rock Galactic, and third-person framing in A~Way~Out (extended 6\,s sequences across ten titles appear in Part~V of the supplementary material), demonstrating strong zero-shot transfer without domain-specific control encoders.

\subsection{Zero-Shot Transfer to Embodied Interaction}
\label{sec:robotics_transfer}
We further evaluate zero-shot transfer to embodied manipulation in \final{robot--robot and human--robot collaboration}~\cite{mw2multiworld} (Fig.~\ref{fig:robotics_transfer}). Conditioned solely on paired initial frames and timed task instructions, the \final{step-100} model generates physically coherent dual-view rollouts across four tasks.

In two-actor collaboration (panels~(a)--(c)), opposing viewpoints stay tightly synchronized on physical state changes: in steel-plate lifting (panel~(b)), both views consistently register the emerging gap beneath the plate while keeping the blue and orange grippers anchored in A's and B's foregrounds; dual-arm jar opening (panel~(a)) and human--robot colander handoff (panel~(c)) similarly track lid separation and transfer across opposite sides of the workspace. \final{In panel~(d), the thrower sees the robot dog approach with the yellow disc in its front gripper. From the dog's camera, the disc stays in the foreground as the thrower comes back into view. Figs.~S6--S9 in Part~V of the supplementary material show six-second continuations of all four tasks.} Together, these results demonstrate CoWorld Model's potential as a generalizable multi-view simulator for embodied manipulation.

\subsection{Comparison of Conditioning Interfaces}
\label{sec:gta_architecture}
\begin{table*}[!t]
\centering\footnotesize
\caption{\textbf{Comparison of H3 conditioning interfaces.} Scores are averaged equally across five sources (50 test pairs each). \final{All three models are evaluated at step 100.} \textbf{Bold} and \underline{underlining} mark the best and second-best means.}
\label{tab:gta_architecture}
\setlength{\tabcolsep}{3pt}
\renewcommand{\arraystretch}{1.05}
\begin{tabularx}{\textwidth}{l*{8}{Y}}
\toprule
\multirow{2}{*}{\textbf{Method}} & \multicolumn{3}{c}{\textbf{Visual quality and text}} & \multicolumn{2}{c}{\textbf{Cross-view agreement}} & \multicolumn{3}{c}{\textbf{Reference motion}}\\
\cmidrule(lr){2-4}\cmidrule(lr){5-6}\cmidrule(lr){7-9}
 & DOVER$\uparrow$ & AES$\uparrow$ & VS2$\uparrow$ & CVC$\uparrow$ & SEC$\uparrow$ & AAE$\downarrow$ & MagError$\downarrow$ & DirAcc$\uparrow$\\
\midrule
SolarWM & 0.361 & 4.505 & \underline{13.468} & 0.848 & 0.836 & \textbf{60.415} & \textbf{1.144} & \underline{0.440}\\
H3-World & \underline{0.386} & \underline{4.634} & 13.118 & \underline{0.871} & \underline{0.857} & 66.759 & 1.219 & 0.402\\
\rowcolor{cwTableOurs}
\textbf{CoWorld Model} & \textbf{0.442} & \textbf{5.005} & \textbf{13.597} & \textbf{0.891} & \textbf{0.873} & \underline{63.203} & \underline{1.190} & \textbf{0.444}\\
\bottomrule
\end{tabularx}
\end{table*}
To validate unified semantic control conditioning against alternative paradigms on the same H3 backbone, we compare CoWorld Model with SolarWM~\cite{mw2solarwm} and H3-World~\cite{h3world}, each fine-tuned from pretrained weights on paired video from the same five \dataset sources under its native interface: SolarWM injects explicit camera geometry, H3-World routes actions into temporal latents, and CoWorld Model encodes timed actions and camera motion in one global prompt via the native text pathway (evaluated on the same 250 test pairs; Table~\ref{tab:gta_architecture}).

In Table~\ref{tab:gta_architecture}, CoWorld Model ranks first on six of the eight metrics and clearly leads in visual fidelity and cross-view coherence. Although SolarWM's explicit geometric conditioning yields slightly lower flow errors (AAE 60.415 vs.\ 63.203; MagError 1.144 vs.\ 1.190), adding domain-specific geometric pathways degrades H3's visual priors, reducing DOVER (0.361 vs.\ 0.442), AES (4.505 vs.\ 5.005), CVC (0.848 vs.\ 0.891), and SEC (0.836 vs.\ 0.873). Against H3-World, CoWorld Model wins on all eight metrics (+0.056 DOVER, +0.371 AES, +0.479 VS2, +0.020 CVC, +0.016 SEC, and +0.042 DirAcc), confirming that reusing the native text pathway eases optimization and prevents visual collapse (system settings and recording-level bootstrap intervals appear in Part~IV of the supplementary material).

%% file: secs/6_conclusion.tex
\section{Conclusion}
\hutnew{In this paper, we presented \textbf{CoWorld}, a unified dataset-and-modeling framework that expands multi-agent world modeling across everyday real-world interactions and diverse multiplayer games. First, \dataset unifies 415~view-hours of synchronized paired-view video across two-wearer real-world recordings, instrumented GTA~V sessions, and three curated multiplayer titles under a common episode schema and three-layer temporal annotation protocol aligning participant actions, shared scene events, and per-view camera motion. Building on this corpus, CoWorld Model pairs synchronized side-by-side view packing with unified semantic control conditioning to adapt a pretrained video generator through its native visual and text pathways without bespoke cross-view branches or domain-specific control encoders. Extensive evaluations across all five sources demonstrate that CoWorld Model achieves state-of-the-art cross-view consistency, visual fidelity, and motion accuracy, while generalizing zero-shot to unseen games and embodied manipulation scenarios.}

\noindent\textbf{Limitations and future work.} Two architectural and modeling limitations point directly to future extensions. First, both our paired episode format and side-by-side canvas packing currently model two-participant interactions; scaling to general multi-agent settings with three or more simultaneous participants, dynamic agent entry and exit, and variable view layouts will require more flexible multi-view tokenization beyond fixed horizontal packing. Second, CoWorld Model currently generates finite-horizon offline clips from an initial observation pair rather than sustaining very long-horizon interactive rollouts online; extending the model toward real-time streaming generation with persistent spatial and episodic memory remains an important direction for future work, enabling multiple agents to revisit earlier regions, preserve world state over very long horizons, and react causally to new actions.

\noindent\textbf{\final{Ethical considerations.}} \final{Our dataset follows a scene-centric acquisition protocol that focuses on public outdoor environments and their natural dynamics rather than specific pedestrians. Passersby may appear incidentally as part of the surrounding environment, but are never intentionally targeted, tracked, or filmed in close-up. We neither collect nor annotate personal identities; the dataset is intended strictly for visual understanding and generation rather than personal identification or surveillance. To mitigate privacy risks, we filter out video clips containing sensitive personal information or private activities and provide a privacy-related data-removal request mechanism.}

%% file: secs/supplementary.tex
\section*{Overview}
Each CoWorld example tracks a shared interaction from two synchronized cameras. The five parts below detail the corpus accounting, conditioning protocol, evaluation metrics, extended quantitative analyses, and qualitative sequences.

\vspace{4pt}
\noindent\begin{tabularx}{\columnwidth}{@{}l>{\raggedright\arraybackslash}X@{}}
\textbf{Part~\ref{app:dataset_protocol}} & Source inventories, annotation counts, and the GTA~V capture audit.\\[2pt]
\textbf{Part~\ref{app:conditioning}} & Participant and camera assignments, trajectory-to-text and action-merging rules, training hyperparameters, source sampling, and runtime.\\[2pt]
\textbf{Part~\ref{app:benchmark_protocol}} & Frame sampling, feature extraction, optical flow, and aggregation for all eight metrics.\\[2pt]
\textbf{Part~\ref{app:h3_results}} & H3 conditioning comparison settings and recording-level uncertainty across GTA~V sessions.\\[2pt]
\textbf{Part~\ref{app:galleries}} & Extended 6\,s four-model comparisons, five-source and unseen-game galleries, and embodied manipulation sequences.\\
\end{tabularx}

\section{Data Sources and Annotation Coverage}
\label{app:dataset_protocol}

\begin{figure*}[!t]
\centering
\includegraphics[width=0.95\textwidth]{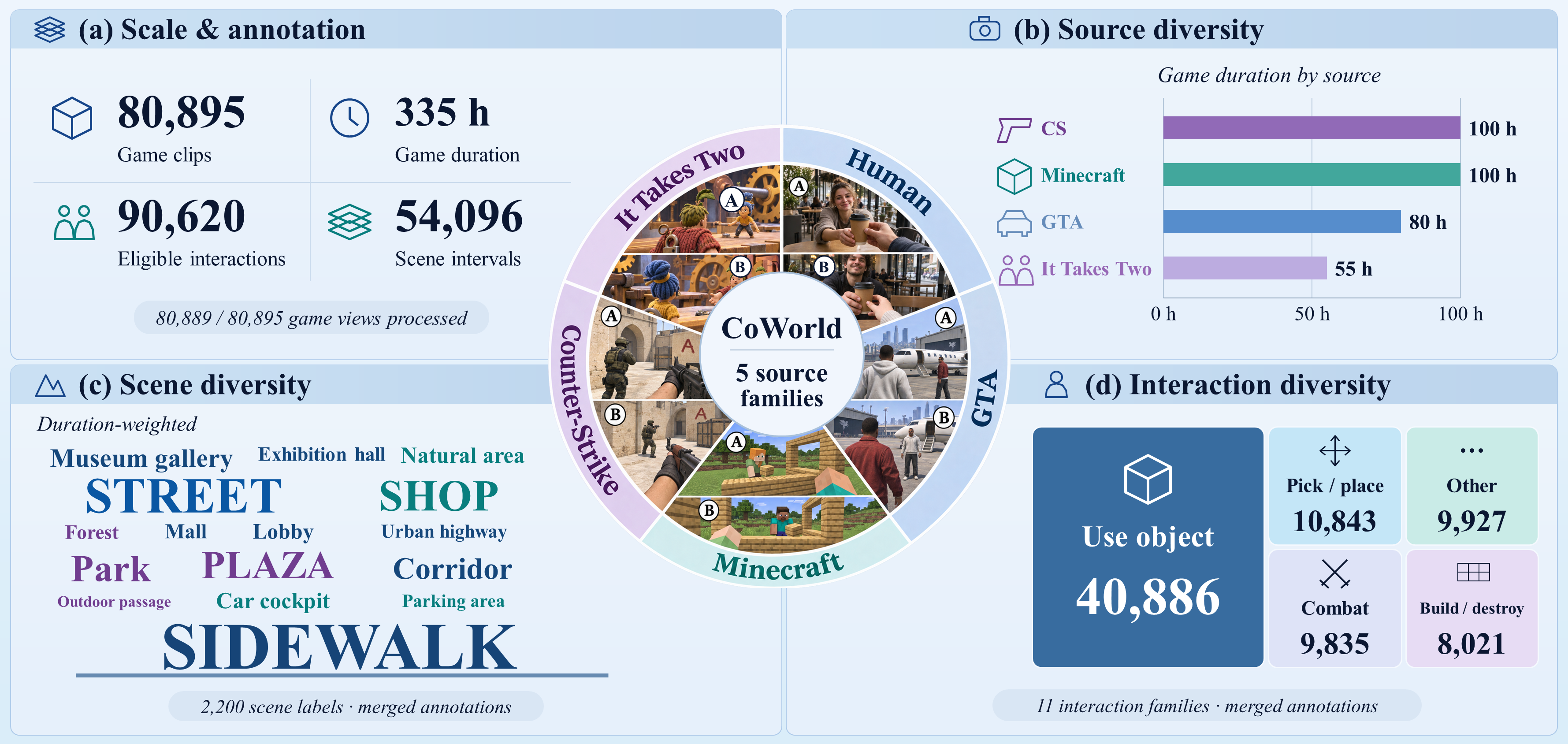}
\caption{Source and annotation overview. Panels (a) and (b) summarize the four-game inventory (335 view-hours across 80,895 game clips, with 80,889 processed game views) together with the merged corpus totals of 90,620 eligible interactions and 54,096 scene intervals. Panels (c) and (d) show duration-weighted scene labels (2,200 distinct labels) and top interaction-family counts across the merged annotations. The central A/B panels depict representative pairs from each source family, with equal sector widths.}
\label{fig:source_overview}
\end{figure*}

The annotated corpus totals 415 view-hours: 80 view-hours each from two-wearer real-world recordings and instrumented GTA~V sessions, and 255 view-hours across 80,053 individual view clips curated from Minecraft (22,040), Counter-Strike (6,019), and It Takes Two (51,994). Because curated game releases segment recordings at varying boundaries, an exported view clip may cover only part of a longer interaction (Fig.~\ref{fig:source_overview}).

\noindent\textbf{Paired duration.} Let $U_{e,v}$ denote the union of valid intervals (in seconds) in view $v$ of source event $e$. View-hours sum $|U_{e,v}|/3600$ over events and views, whereas paired hours sum $|U_{e,A}\cap U_{e,B}|/3600$ over events. Across the 310 human recording pairs, pairs already synchronized at start require no trimming, while trimming the 115 offset pairs to their common support yields 14.09 paired hours. Overlapping windows and identity-augmented variants inherit their parent event identifier and dataset split, so raw view-hour totals do not directly equate to unique paired hours.

\noindent\textbf{Source reuse terms.} Curated gameplay intervals remain subject to upstream release terms (e.g., CounterStrike-1K distributes its artifacts under CC BY-NC~4.0 to the extent of its authors' rights~\cite{mw2counterstrike1k}, and MultiWorld's public release plan for It Takes Two covers a subset from one chapter~\cite{mw2multiworld}).

\subsection{From Source Time to Annotation Time}
Across paired human recordings, shared audio estimates each pair's relative temporal offset. Already-aligned pairs are retained directly, whereas the 115 offset pairs are trimmed so both streams begin at their common interval: an annotation at source time $t$ shifts to $t-s_v$ (for stream start $s_v$) and is clipped to the trimmed interval. All 230 trimmed streams and their shifted annotation maps were verified for temporal and file integrity.

In GTA~V, monotonic sequence indices link player controls to server snapshots, while per-client clock offset and drift estimates map local video timestamps onto server time. For curated gameplay, timing alignment uses the strongest signal available in each upstream release: Minecraft retains upstream episode and player-view assignments~\cite{mw2solaris,mw2polisv1,mw2polisfixedskins}; Counter-Strike maps player views onto a shared round clock via round-start ticks and tick rates when available~\cite{mw2xego,mw2counterstrike1k}; and It Takes Two extracts paired perspectives from upstream dual-view or split-screen recordings~\cite{mw2multiworld}. Every indexed window preserves its source and alignment metadata.

\begin{table}[!t]
\centering
\caption{Paired-record relation statistics on a 12,651-record analysis subset (out of 90,620 total eligible interactions in Fig.~\ref{fig:source_overview}). Each record contains two views; the final column counts eligible labels whose actor and target are the two participants, corroborated by either view.}
\label{tab:annotation_analysis_sample}
\footnotesize
\setlength{\tabcolsep}{4pt}
\renewcommand{\arraystretch}{1.05}
\begin{tabularx}{\columnwidth}{@{}l>{\raggedleft\arraybackslash}X>{\raggedleft\arraybackslash}X>{\raggedleft\arraybackslash}X@{}}
\toprule
\textbf{Source} & \textbf{Paired records} & \textbf{Eligible labels} & \textbf{Linking both}\\
\midrule
Human & 310 & 4,336 & 187\\
GTA & 229 & 5,515 & 12\\
Minecraft & 2,034 & 5,321 & 23\\
Counter-Strike & 598 & 6,489 & 50\\
It Takes Two & 9,480 & 5,014 & 164\\
\midrule
\textbf{Total} & \textbf{12,651} & \textbf{26,675} & \textbf{436}\\
\bottomrule
\end{tabularx}
\end{table}

In Table~\ref{tab:annotation_analysis_sample}, each paired record is counted once under paired records, alongside its eligible interaction labels and the subset linking both participants as actor and target (e.g., 187 of 4,336 eligible human labels, or 4.3\%, directly link the two wearers).

\subsection{Signals Recorded in GTA}
\label{app:gta_audit}
Table~\ref{tab:gta_fields} lists the fields linking the two player streams to a shared server snapshot. The sampling and activity summaries below follow the validity conditions defined in Tables~\ref{tab:gta_actions} and~\ref{tab:gta_sampling}.

\begin{table*}[!t]
\centering
\caption{Signals recorded in the instrumented GTA~V sessions.}
\label{tab:gta_fields}
\footnotesize
\setlength{\tabcolsep}{5pt}
\renewcommand{\arraystretch}{1.08}
\begin{tabularx}{\textwidth}{@{}>{\raggedright\arraybackslash}p{0.18\textwidth}>{\raggedright\arraybackslash}X@{}}
\toprule
\textbf{Signal group} & \textbf{Recorded fields} \\
\midrule
Time and identity &
\texttt{episode\_id}, \texttt{sample\_seq}, \texttt{server\_monotonic\_ns}, \texttt{server\_wall\_time\_ns}; client \texttt{agent\_id}, \texttt{sample\_seq\_estimate}, \texttt{client\_monotonic\_ms} \\
On-foot controls &
\texttt{move\_forward}, \texttt{move\_right}, \texttt{jump}, \texttt{sprint}, \texttt{crouch}, \texttt{interact}, \texttt{enter\_exit\_vehicle}, \texttt{primary\_action}, \texttt{secondary\_action} \\
Vehicle controls &
\texttt{steering}, \texttt{throttle}, \texttt{brake}, \texttt{handbrake}, \texttt{exit\_vehicle} \\
View and input metadata &
\texttt{look\_yaw\_delta}, \texttt{look\_pitch\_delta}, \texttt{keyboard}, \texttt{mouse}, \texttt{aggregation}, \texttt{availability} \\
Camera and local state &
\texttt{camera\_position}, \texttt{camera\_rotation}, \texttt{camera\_fov}, \texttt{camera\_mode}, \texttt{player\_head\_position}, \texttt{render\_resolution}, \texttt{frame\_counter}; local \texttt{position}, \texttt{health}, \texttt{in\_vehicle}, \texttt{alive} \\
Player world state &
\texttt{dataset\_entity\_id}, \texttt{network\_id}, \texttt{model\_hash}, \texttt{position}, \texttt{rotation}, \texttt{linear\_velocity}, \texttt{health}, \texttt{current\_vehicle\_id}, \texttt{seat}, \texttt{action\_mode} \\
Vehicles and other entities &
Vehicle identity, pose, linear velocity, health, and driver/passenger associations; \texttt{peds}, \texttt{objects} \\
Environment and task &
\texttt{weather}, \texttt{time\_of\_day}, \texttt{routing\_bucket}, \texttt{scenario\_seed}, \texttt{population\_mode}, \texttt{world\_state\_completeness}; task \texttt{phase} and stage-dependent fields \\
Video-frame time index &
\texttt{frame\_index}, \texttt{video\_pts\_ns}, \texttt{sidecar\_monotonic\_ns}, \texttt{estimated\_sample\_seq}, \texttt{server\_time\_estimate\_ns}; aligned \texttt{clock\_alpha}, \texttt{clock\_beta\_ns} \\
\bottomrule
\end{tabularx}
\end{table*}

\subsection{Sampling and Activity in GTA}
Activity counts distinguish driver-seat occupancy from active vehicle control, since a player seated in a car or aircraft may remain stationary or on the ground. Because server world snapshots, client controls, and video frames are logged at different rates, missingness is tracked separately: coverage gaps count absent client actions at any existing server snapshot (including stream ends), whereas internal gaps require valid samples on both sides. Cross-agent synchronization is summarized by the per-episode 95th-percentile separation between aligned player timestamp indices.

\begin{table*}[!t]
\centering
\caption{Activity and control indicators in GTA~V. A player sample can satisfy multiple conditions simultaneously.}
\label{tab:gta_actions}
\footnotesize
\setlength{\tabcolsep}{5pt}
\renewcommand{\arraystretch}{1.05}
\begin{tabularx}{\textwidth}{@{}>{\raggedright\arraybackslash}p{0.28\textwidth}>{\raggedright\arraybackslash}Xr@{}}
\toprule
\textbf{Operation} & \textbf{Operational definition} & \textbf{Share} \\
\midrule
On-foot movement without sprint & On-foot mode; movement axis active; sprint inactive & 17.16\% \\
Movement with sprint input & On-foot mode; movement axis and sprint active & 7.52\% \\
Vehicle driver-seat occupancy & Vehicle mode and matched driver seat, including stationary samples & 28.35\% \\
Active vehicle control by driver & Driver-seat occupancy and active throttle, steering, or brake & 21.64\% \\
Plane driver-seat occupancy & Driver-seat occupancy with a matched plane model & 2.04\% \\
Helicopter driver-seat occupancy & Driver-seat occupancy with a matched helicopter model & 0.85\% \\
Jump input & On-foot mode; jump active & 0.46\% \\
Attack input & On-foot mode; primary action active & 2.06\% \\
Aim / secondary-action input & On-foot mode; secondary action active & 7.33\% \\
Crouch input & On-foot mode; crouch active & 0.06\% \\
Vehicle entry / exit input & Mode-appropriate entry/exit control active & 0.20\% \\
View-rotation input & Absolute yaw or pitch delta exceeds $10^{-5}$ & 34.78\% \\
\bottomrule
\end{tabularx}
\par\smallskip
\begin{minipage}{\textwidth}\raggedright
\footnotesize
A button is active when its held or pressed flag is true, and movement or vehicle axes use an absolute threshold of 0.05. Driver-seat occupancy is determined by matching episode, sampling sequence, and agent with \texttt{seat}$=-1$; aircraft types are identified from recorded model hashes via the Cfx.re vehicle-model reference.
\end{minipage}
\end{table*}

\begin{table*}[!t]
\centering
\caption{Sampling, missingness, and timing measurements for the GTA~V dataset. Rate summaries report medians with ranges across episodes or player streams.}
\label{tab:gta_sampling}
\footnotesize
\setlength{\tabcolsep}{5pt}
\renewcommand{\arraystretch}{1.05}
\begin{tabularx}{\textwidth}{@{}>{\raggedright\arraybackslash}p{0.24\textwidth}>{\raggedright\arraybackslash}p{0.26\textwidth}>{\raggedright\arraybackslash}X@{}}
\toprule
\textbf{Measurement} & \textbf{Observed result} & \textbf{Definition} \\
\midrule
World-state sampling rate & 9.9997~Hz [9.8169, 10.0010] & First-to-last server timestamps, separately for each episode; target 10~Hz. \\
Client/action sampling rate & 10.0014~Hz [5.9271, 10.2483] & Client timestamps, separately for each player stream; target 10~Hz. \\
Frame-index rate & 19.9993 FPS [19.4065, 20.0008] & PTS-derived rate for available frame-index streams; target 20 FPS. \\
World-sequence internal gaps & 0.0211\% & Missing sequence slots between each episode's first and last recorded world sample. \\
Action coverage gaps & 1.5273\% & Missing player--sample associations relative to all expected players at existing world samples, including uncovered stream ends. \\
Action-sequence internal gaps & 0.3338\% & Missing sequence slots within each action stream's own first-to-last interval. \\
Player absence from world state & 1.1624\% & Missing player observations relative to all expected players per existing world snapshot. \\
Cross-agent index difference & P95: 39.91--42.17~ms & Range of per-episode P95 values for episodes with final aligned indices on both sides. \\
\bottomrule
\end{tabularx}
\end{table*}

\section{Conditioning the Two Views}
\label{app:conditioning}

Each training example pairs a side-by-side initial frame, a global text prompt, and a synchronized target video on one shared clock. The prompt binds each camera to its panel, specifies timed participant actions, and describes per-view camera motion, while both continuations contribute jointly to H3's training loss in their original panel positions. The LoRA adapter is trained for 100 optimizer updates on 1,085 paired clips jointly across real-world human recordings and all four game sources, and all main-paper evaluations use the step-100 checkpoint.

\subsection{A Worked Example}
In the hovercar example in the method figure, the initial pair places the blue leader's cockpit on the left and the orange follower's cockpit on the right. From 0 to 1.40\,s, the prompt instructs the blue car to accelerate while the orange car shifts left into its wake; from 1.40 to 3.25\,s, the leader's camera pans to the left into the bend, followed by the follower's camera from 1.65 to 3.25\,s. By 2.58\,s, the left cockpit looks into the approaching curve while the right cockpit tracks the leader and its twin cyan slipstream trails ahead.

\noindent\textbf{Information available to the generator.} At inference, the generator receives only the initial observation pair and the timed instructions (including an explicitly stationary camera when requested); full-clip descriptions, realized object trajectories, and future RGB frames are excluded. The same prompt structure supports both multi-actor scenes (one camera per actor) and single-arm dual-camera tasks (fixed eye and wrist cameras).

\noindent\textbf{Recovering the two streams.} Given an initial composite canvas of width $W$ with left-panel width $W_A$, columns $[0,W_A)$ are assigned to view~A and $[W_A,W)$ to view~B across every generated frame. Holding this boundary fixed prevents scene motion from shifting view ownership and preserves native aspect ratios even when $W_A \neq W_B$.

\subsection{Constructing Unified Prompts from Camera Trajectories and Actions}
Each CoWorld Model prompt combines timestamped camera-motion phrases derived from per-view trajectories with original per-view action annotations on a single timeline, fixing view~A to the left panel and view~B to the right panel. The prompt header and camera-motion phrasing follow H3's pretrained structured prompt format, pairing the horizontally concatenated initial frame (\texttt{<Picture 1>}) with the assembled text prompt.

\noindent\textbf{Converting camera trajectories to text.} We compute each view's motion in its own local camera frame from adjacent valid simulator poses or estimated pose keyframes using the actual timestamp difference $\Delta t$. Given camera-to-world rotation matrices $R_i$, we form the relative rotation $R_i^\top R_{i+1}$, convert it to a local axis--angle rotation vector, and divide by $\Delta t$. Expressing signed angular velocity in local camera coordinates directly separates leftward/rightward yaw from upward/downward pitch. All event timestamps are mapped onto the 158-frame, 24\,FPS ($\approx 6.58$\,s) clip timeline and serialized with the camera-motion phrase lexicon in Table~\ref{tab:camera_phrase_lexicon}.

\begin{table*}[!t]
\centering
\caption{Camera-motion phrase lexicon used in CoWorld Model conditioning prompts.}
\label{tab:camera_phrase_lexicon}
\footnotesize
\setlength{\tabcolsep}{6pt}
\renewcommand{\arraystretch}{1.06}
\begin{tabularx}{\textwidth}{@{}lXl@{}}
\toprule
\textbf{Camera motion} & \textbf{Caption phrase} & \textbf{Applicability}\\
\midrule
Yaw left / right & \texttt{pans to the left} / \texttt{pans to the right} & All five sources\\
Pitch up / down & \texttt{tilts up} / \texttt{tilts downward} & All five sources\\
Forward / backward translation & \texttt{translates forward} / \texttt{pulls backward} & GTA~V only\\
Near-static pose & \texttt{remains at a fixed position with a fixed orientation} & GTA~V only\\
\bottomrule
\end{tabularx}
\end{table*}

\noindent\emph{Estimated-pose sources (human recordings, Minecraft, Counter-Strike, and It Takes Two).} Only yaw and pitch rotations passing reliability thresholds are emitted: each adjacent valid interval must reach an axis angular speed of at least $10^\circ/\text{s}$ and account for at least $75\%$ of the maximum absolute component across all three rotation axes. Consecutive same-sign intervals merge into a camera-motion event only when cumulative rotation reaches at least $10^\circ$, duration is at least $0.25$\,s, and directional consistency is at least $0.85$. Low-confidence segments, trajectory breaks, and sub-threshold intervals are omitted so missing pose estimates are never conflated with a stationary camera.

\noindent\emph{Instrumented GTA~V.} GTA~V uses native simulator poses. World position differences are projected into the local camera frame and aggregated over $0.6$\,s windows (merged up to $1.4$\,s when sample coverage is sparse). Translation and rotation components require lower bounds of $0.05$ game units/s and $0.5^\circ/\text{s}$, respectively, at least $25\%$ of the largest axis within the same modality, and directional consistency of at least $0.8$. Simultaneous reliable motions in one view are joined with \texttt{and} (e.g., \texttt{the camera translates forward and pans to the left}), whereas near-zero translation and rotation emit the explicit fixed-camera phrase.

\noindent\textbf{Merging per-view actions and sorting the global timeline.} Each per-view action interval is intersected with the clip window, shifted relative to clip start, and prefixed with \texttt{In the left view, ...} or \texttt{In the right view, ...}, preserving the original observed description (including Chinese annotations where present) while omitting empty or non-overlapping entries. Single-view actions emit only the active view, while overlapping dual-view actions are retained independently. All camera-motion and action lines are then sorted chronologically by \texttt{(start\_time, end\_time)} while keeping their native spans; during training, aligned left/right camera motions may share a line while action intervals remain separate, whereas the shared-interval inference variant merges all camera and action boundaries onto one piecewise-constant timeline. Requiring at least one valid action interval yields 1,085 training pairs covering 2,091 action intervals (409 single-view-action pairs and 676 dual-view-action pairs).

\noindent\textbf{Training prompt excerpt (Minecraft).} In the example below, camera motion ends at 6.500\,s while the two per-view actions extend to the end of the 158-frame clip (6.583\,s), so both windows remain separate (English translations of the original Chinese action descriptions are shown in brackets):

\vspace{4pt}
\noindent\fcolorbox{black!25}{black!3}{\begin{minipage}{\dimexpr\columnwidth-2\fboxsep-2\fboxrule\relax}\ttfamily\scriptsize\raggedright
For the target video, at 0.00 seconds into the target video, <Picture 1> (from [Shot 1]) is fully referenced.\\[3pt]
From 00:06.000 to 00:06.500. In the left view, the camera tilts downward. In the right view, the camera pans to the left.\\[2pt]
From 00:06.000 to 00:06.583. In the left view, [Chinese original: the player places cobblestone sequentially on the grass to lay out the building foundation outline]\\[2pt]
From 00:06.000 to 00:06.583. In the right view, [Chinese original: from a first-person view, the player holds cobblestone and places blocks cell by cell to enclose a square stone foundation with reserved openings]
\end{minipage}}
\vspace{4pt}

\subsection{Implementation Details, Hyperparameters, and Runtime}
We fine-tune MiniMax-H3 Base for paired-view image-to-video generation using horizontally concatenated first frames and the timestamped, view-specific prompts described above. Training canvases span 158 frames at 24\,FPS ($\approx 6.58$\,s) at spatial resolutions of $2624\times736$, $1920\times736$, or $1952\times736$. Table~\ref{tab:training_hyperparams} summarizes optimization, LoRA, hardware, and inference settings.

\begin{table*}[!t]
\centering
\caption{Training and inference hyperparameters for CoWorld Model.}
\label{tab:training_hyperparams}
\footnotesize
\setlength{\tabcolsep}{5pt}
\renewcommand{\arraystretch}{1.08}
\begin{tabularx}{\textwidth}{@{}>{\raggedright\arraybackslash}p{0.19\textwidth}>{\raggedright\arraybackslash}X@{}}
\toprule
\textbf{Component} & \textbf{Setting}\\
\midrule
Base model \& prompt & MiniMax-H3 Base (frozen backbone); horizontally concatenated first frames; annotation-derived, timestamped, view-specific prompts.\\
Optimizer & AdamW, constant learning rate $1\times10^{-5}$, $\beta=(0.9, 0.999)$, $\epsilon=10^{-8}$, weight decay $0$, no warmup, gradient clipping threshold $1.0$.\\
Batch size \& schedule & 16 paired clips per optimizer update (8 GPUs, 1 pair per GPU, gradient accumulation 2); 100 optimizer updates total, reported evaluation at step 100.\\
LoRA adapters & $r=64$, $\alpha=64$, dropout $0$; inserted into attention (\texttt{attn.to\_q}, \texttt{attn.to\_k}, \texttt{attn.to\_v}, \texttt{attn.to\_out.0}) and FFN (\texttt{ff.net.0.proj}, \texttt{ff.net.2}) projections across 50 main Transformer blocks and 2 token refiner blocks (312 linear layers; 345,899,008 trainable parameters).\\
Training objective & CFG-aware flow matching with training guidance scale $4.0$ (unconditional branch retains the packed first frame with empty text encoding); audio loss weight $0$.\\
Canvas \& length & 158 frames at 24\,FPS ($\approx 6.58$\,s), height 736 pixels, aspect-ratio-preserving width aligned to a multiple of 32 ($2624\times736$, $1920\times736$, or $1952\times736$).\\
Hardware \& precision & Single node with $8\times$ NVIDIA H200 GPUs; FSDP2, BF16 forward parameters, FP32 gradient reduction, gradient checkpointing, and FlashAttention-3.\\
Inference & 30 Euler denoising updates (30 DiT forward passes), CFG scale $1.0$; 8-GPU parallel generation (one paired clip per H200), deterministic per-case seeds.\\
\bottomrule
\end{tabularx}
\end{table*}

\noindent\textbf{Five-source training mixture and sampling.} All 1,085 training pairs are pooled into a single manifest and shuffled with a fixed-seed \texttt{DistributedSampler} (seed 42) under equal per-sample weighting, so source-level shares match the filtered clip counts (Table~\ref{tab:source_sampling}), totaling 1,600 sample reads over 100 optimizer updates (16 pairs per update).

\begin{table}[!t]
\centering
\caption{Five-source training mixture across the 1,085 unified training pairs.}
\label{tab:source_sampling}
\footnotesize
\setlength{\tabcolsep}{4pt}
\renewcommand{\arraystretch}{1.05}
\begin{tabularx}{\columnwidth}{@{}Xrr@{}}
\toprule
\textbf{Source} & \textbf{Pairs} & \textbf{Share (\%)}\\
\midrule
Real-world human & 400 & 36.87\\
GTA~V & 36 & 3.32\\
Minecraft & 233 & 21.47\\
Counter-Strike & 234 & 21.57\\
It Takes Two & 182 & 16.77\\
\midrule
\textbf{Total} & \textbf{1,085} & \textbf{100.00}\\
\bottomrule
\end{tabularx}
\end{table}

\noindent\textbf{Training and inference runtime.} Measured from precomputed feature caches on one $8\times$ H200 node, the 100-update run consumes 8.25\,h of cumulative update compute (mean 297.1\,s per update) and $\approx 14.57$\,h wall-clock through final validation (including initialization, five 32-clip validation rounds, and checkpoint saving). At inference on $8\times$ H200 GPUs, end-to-end step-100 generation and decoding average 12.90\,min per pair on a single GPU with per-view timeline prompts and 12.94\,min per pair with shared-interval joint prompts.

\section{Evaluation Metrics}
\label{app:benchmark_protocol}

The four-model benchmark evaluates 50 pairs from each of the five sources, giving every system the same initial frame pair for each clip. Per-view metrics average views A and B within each clip, whereas CVC and SEC directly score the paired views. We average clip scores within each source and weight the five source means equally.

\subsection{Visual Quality and Text Alignment}
\noindent\textbf{DOVER.} The technical and aesthetic branches of DOVER~\cite{mw2dover} sample the native sequence of each view (including the initial frame), using three 32-frame clips for the technical branch and one 32-frame clip for the aesthetic branch. Given branch means $d_t$ and $d_a$, the view score is
\begin{equation*}
\operatorname{sigmoid}\!\left(0.6104\,\frac{d_t-0.1107}{0.07355}
                         +0.3896\,\frac{d_a+0.08285}{0.03774}\right),
\end{equation*}
applied prior to averaging across the two views.

\noindent\textbf{AES and VS2.} Indexing the initial frame as 0, we sample frames $1,5,9,\ldots$ at the native frame rate and encode them with CLIP ViT-L/14~\cite{mw2clip}. Let $f_{v,k}$ denote the unit-normalized image embedding for view $v$ at sampled time $k$, and $q$ the unit-normalized embedding of the clip's shared test description (truncated to 77 tokens). The LAION linear aesthetic head $h$ yields $\mathrm{AES}=h(f_{v,k})$, while $\mathrm{VS2}=100\,f_{v,k}^{\top}q$; both are averaged over sampled times and views, sharing one evaluation description across all compared methods per pair.

\subsection{Framewise and Clip-Level Cross-View Agreement}
For $K$ corresponding instants, let $a_k=f_{A,k}$, $b_k=f_{B,k}$, $\bar a=K^{-1}\sum_k a_k$, and $\bar b=K^{-1}\sum_k b_k$. The two cross-view metrics are
\begin{align*}
\mathrm{CVC} &= \frac{1}{K}\sum_{k=1}^K a_k^\top b_k, \\
\mathrm{SEC} &= \bar a^\top\bar b = \frac{1}{K^2}\sum_{k=1}^K\sum_{j=1}^K a_k^\top b_j.
\end{align*}
Whereas CVC compares synchronized frame pairs at matching timestamps, SEC evaluates similarity over temporally pooled embeddings without renormalization; permuting frame order in one view therefore alters CVC while leaving SEC unchanged, and both metrics remain appearance-sensitive.

\begin{table*}[t]
\centering
\caption{Paired differences across GTA~V recordings (CoWorld Model minus comparator). Negative values favor CoWorld Model for AAE and MagError, and positive values for the other six metrics. Intervals use identical recording-level resampling across metrics and are unadjusted for multiple comparisons.}
\label{tab:supp_bootstrap}
\footnotesize
\setlength{\tabcolsep}{12pt}
\renewcommand{\arraystretch}{1.06}
\begin{tabular}{@{}lrrrr@{}}
\toprule
& \multicolumn{2}{c}{\textbf{Relative to SolarWM}} & \multicolumn{2}{c}{\textbf{Relative to H3-World}}\\
\cmidrule(lr){2-3}\cmidrule(l){4-5}
\textbf{Metric} & \textbf{Mean difference} & \textbf{95\% interval} & \textbf{Mean difference} & \textbf{95\% interval}\\
\midrule
DOVER & $+0.093$ & $[0.077, 0.111]$ & $+0.048$ & $[0.040, 0.055]$\\
AES & $+0.381$ & $[0.214, 0.595]$ & $+0.189$ & $[0.142, 0.243]$\\
VS2 & $-0.656$ & $[-0.988, -0.349]$ & $+0.413$ & $[0.265, 0.558]$\\
CVC & $+0.050$ & $[0.036, 0.063]$ & $+0.021$ & $[0.016, 0.029]$\\
SEC & $+0.050$ & $[0.036, 0.064]$ & $+0.020$ & $[0.014, 0.027]$\\
AAE & $+1.973$ & $[-2.232, 6.984]$ & $-3.383$ & $[-5.928, -1.309]$\\
MagError & $+0.027$ & $[-0.196, 0.221]$ & $-0.004$ & $[-0.055, 0.053]$\\
DirAcc & $+0.036$ & $[-0.035, 0.114]$ & $+0.040$ & $[0.009, 0.074]$\\
\bottomrule
\end{tabular}
\end{table*}

\subsection{Reference Motion over the First 1.25 Seconds}
For each predicted view and its recorded counterpart, we select the nearest encoded frames at $t=k/8$\,s ($k=0,\ldots,10$, including the initial frame), resize each view to $320\times256$ pixels, and compute optical flow on each adjacent pair with RAFT~\cite{mw2raft} (FlyingThings checkpoint, 20 iterations). Let $p_{jx}, r_{jx}\in\mathbb R^2$ denote predicted and reference displacements (in pixels on the resized grid) at pixel $x$ in interval $j$.

\noindent\textbf{Average angular error (AAE).} Appending a unit constant gives $\tilde p=(p_x,p_y,1)$ and $\tilde r=(r_x,r_y,1)$. With $\epsilon=10^{-6}$, the view score in degrees is
\begin{equation*}
\mathrm{AAE}=\frac{180}{\pi}\operatorname*{mean}_{j,x}
\arccos\!\left[\operatorname{clip}_{[-1,1]}
\!\left(\frac{\tilde p_{jx}^{\top}\tilde r_{jx}}
{\|\tilde p_{jx}\|\,\|\tilde r_{jx}\|+\epsilon}\right)\right],
\end{equation*}
averaged over all pixels, including low-motion regions.

\noindent\textbf{Motion magnitude error (MagError).} Averaging 2D flow magnitudes spatially per interval gives $m^p_j=\operatorname{mean}_x\|p_{jx}\|$ and $m^r_j=\operatorname{mean}_x\|r_{jx}\|$, with
\begin{equation*}
\mathrm{MagError}=\frac{1}{10}\sum_{j=1}^{10}\left|\log\frac{m^p_j+0.1}{m^r_j+0.1}\right|,
\end{equation*}
where per-interval absolute log ratios prevent overprediction in one interval from canceling underprediction in another.

\noindent\textbf{Direction accuracy (DirAcc).} Pooling reference magnitudes across all ten intervals of a view, we retain pixels at or above both the 75th percentile and 0.25 pixels. On this active-motion mask, a hit requires $p^{\top}r/(\|p\|\,\|r\|+\epsilon)\geq0.5$ (within $60^\circ$) and $\|p\|\geq0.1\|r\|$, penalizing stationary predictions in active regions. DirAcc is the hit fraction across all masked pixels and intervals (zero if the mask is empty). Higher DirAcc and lower MagError and AAE indicate closer agreement with the recorded continuation.

\section{Extended Quantitative Results}
\label{app:h3_results}

\subsection{H3 Conditioning Comparison Settings}
In the five-source H3 conditioning comparison reported in the main paper, SolarWM, H3-World, and CoWorld Model are all evaluated at their step-100 checkpoints on matched clip identifiers across the same 250 test pairs (50 per source), generating 158 frames per rollout. SolarWM renders at 20\,FPS and 480-pixel height, whereas H3-World and CoWorld Model render at 24\,FPS and 736-pixel height. DOVER and CLIP-based metrics operate on native sequences while motion metrics use the shared timestamps and $320\times256$ grid in Part~\ref{app:benchmark_protocol}; for SolarWM, differences therefore reflect rendering resolution and frame rate alongside the conditioning interface.

\subsection{Recording-Level Uncertainty on GTA}
To quantify variability across GTA~V recording sessions for fixed checkpoints, we compute clipwise score differences (CoWorld Model minus comparator) on all 50 GTA~V test clips and resample the 16 recording groups with replacement 20,000 times, keeping all clips within each drawn group and taking the 2.5th and 97.5th percentiles of replicate means (Table~\ref{tab:supp_bootstrap}). Against H3-World, CoWorld Model improves CVC by $+0.021$ ($95\%$ interval $[0.016,0.029]$), winning on 46 of 50 clips; against SolarWM, DirAcc averages $+0.036$ with an interval of $[-0.035,0.114]$ that includes zero. Overall, CVC and SEC intervals remain strictly positive against both comparators, motion-direction gains are clearer against H3-World than SolarWM, and motion-magnitude intervals straddle zero in both comparisons.

\section{Extended Qualitative Results}
\label{app:galleries}

\subsection{Four Systems from the Same Initial Pair}
\begin{figure*}[!p]
\centering
\includegraphics[width=\textwidth,height=0.84\textheight,keepaspectratio]{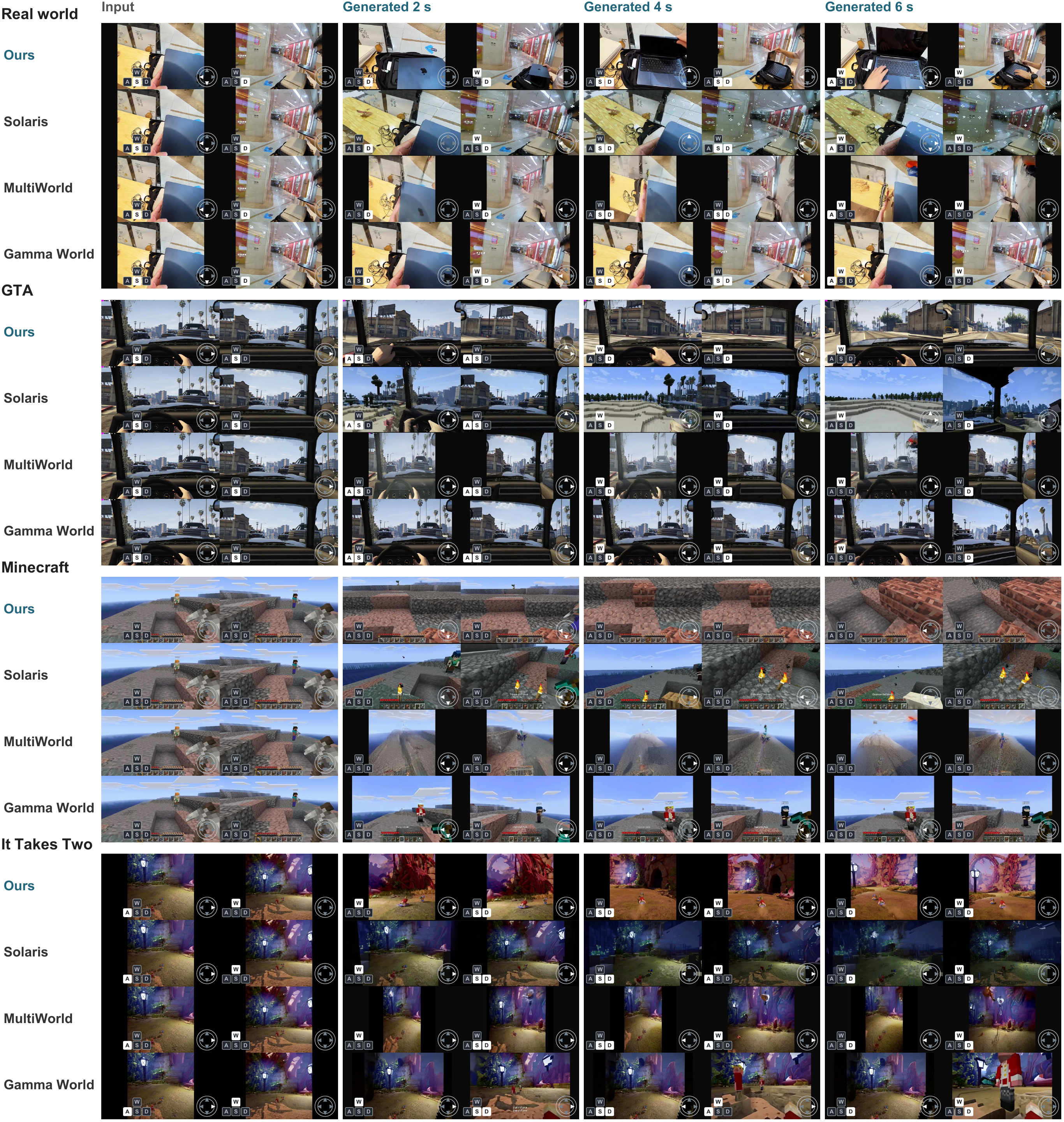}
\caption{Extended 6\,s four-model comparison on real-world human, GTA~V, Minecraft, and It Takes Two inputs. Within each source, rows show CoWorld Model (Ours), Solaris, MultiWorld, and $\gamma$-World; columns show the initial pair and predictions at 2, 4, and 6\,s, with view~A on the left and view~B on the right in each cell.}
\label{fig:supp_comparison}
\end{figure*}

Fig.~\ref{fig:supp_comparison} extends the qualitative comparison in the main paper to 6\,s, showing competing systems across rows and timestamps across columns. In the real-world interaction, CoWorld Model moves the handheld object out of participant~A's foreground while keeping it visible in hand from participant~B's view; in Minecraft, it maintains crisp block geometry and the brick platform across both views over the full 6\,s horizon, whereas baselines exhibit stronger blur or spatial drift.

\subsection{Five-Source and Unseen-Game Galleries}
\begin{figure*}[!p]
\centering
\includegraphics[width=\textwidth,height=0.88\textheight,keepaspectratio]{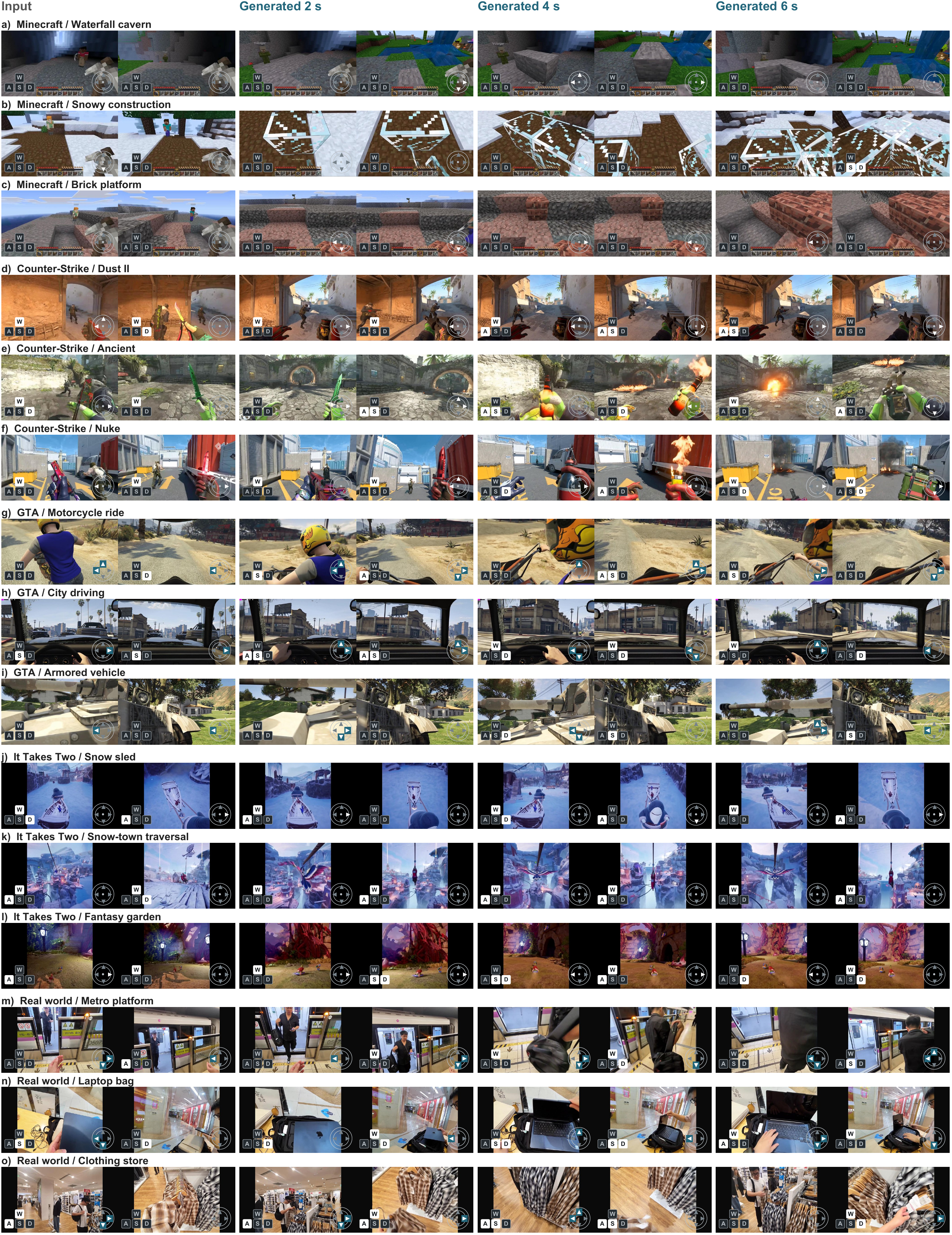}
\caption{Fifteen 6\,s CoWorld Model continuations (three per training source), showing the input pair and predictions at 2, 4, and 6\,s. In the GTA~V motorcycle sequence, the two riders begin facing different directions before converging onto the road; the real-world rows depict two wearers on a metro platform, packing a laptop bag, and browsing a clothing store.}
\label{fig:supp_five_sources}
\end{figure*}

\begin{figure*}[!p]
\centering
\includegraphics[width=\textwidth,height=0.86\textheight,keepaspectratio]{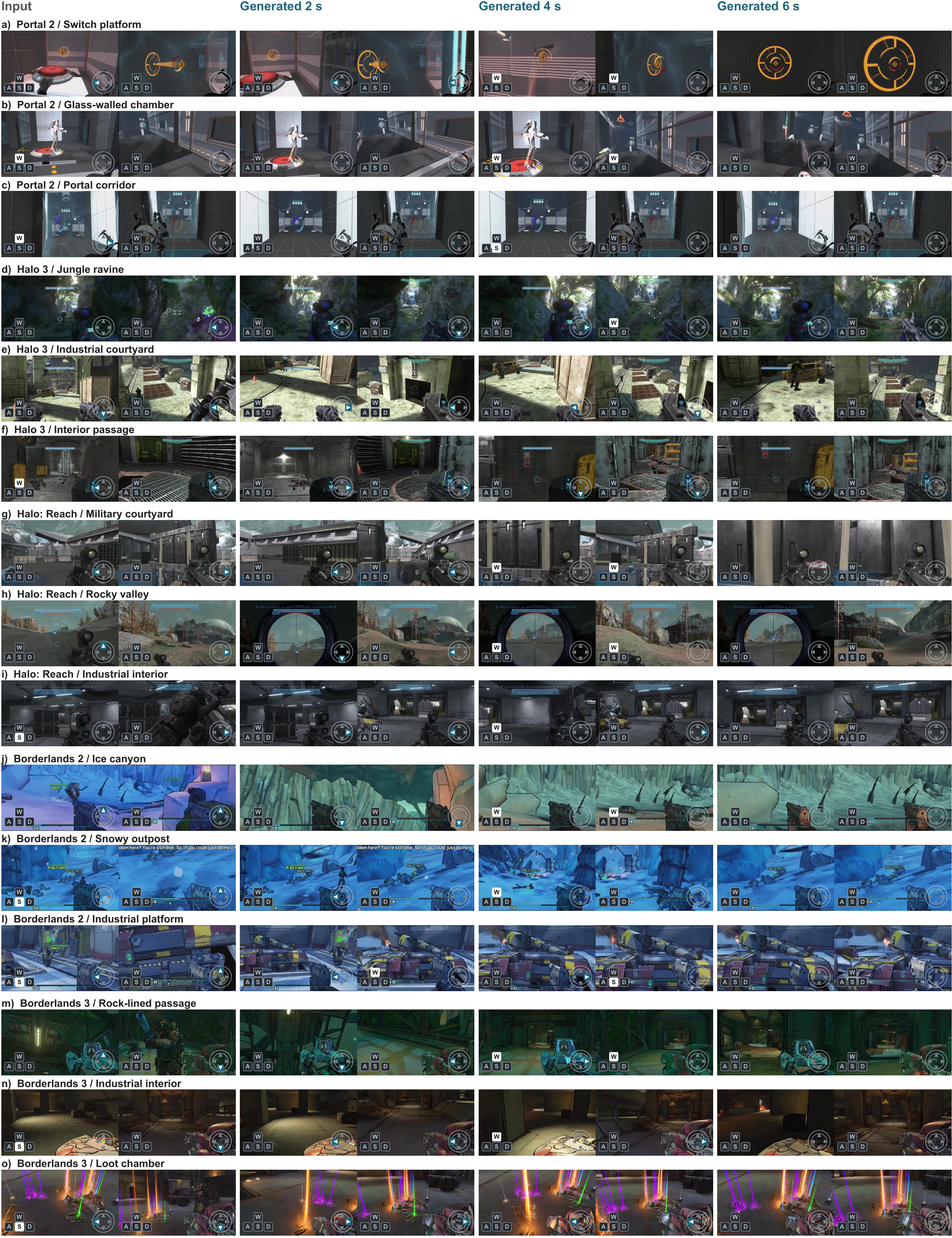}
\caption{Zero-shot 6\,s continuations on Portal~2, Halo~3, Halo: Reach, Borderlands~2, and Borderlands~3 (three scenes per title) using the step-100 adapter, paired initial frames, and timed camera instructions (shown as overlays) at input, 2, 4, and 6\,s. In Portal~2, fixed landmarks such as the red floor switch and glass partition highlight camera rotation consistency across views.}
\label{fig:supp_games_one}
\end{figure*}

\begin{figure*}[!p]
\centering
\includegraphics[width=\textwidth,height=0.86\textheight,keepaspectratio]{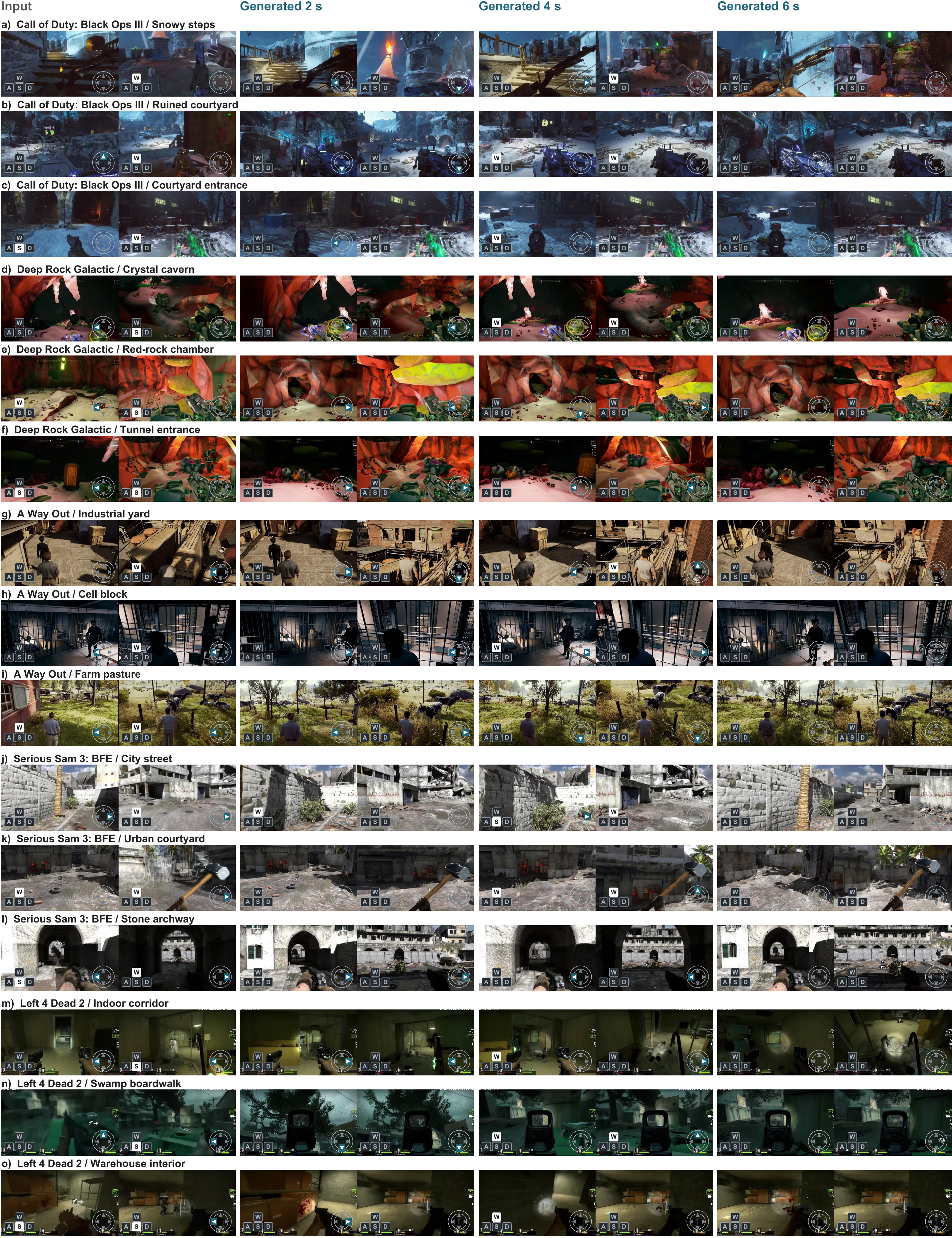}
\caption{Zero-shot 6\,s continuations on Call of Duty: Black Ops~III, Deep Rock Galactic, A~Way~Out, Serious Sam~3: BFE, and Left~4~Dead~2 under the same input, timing, and overlay conventions as Fig.~\ref{fig:supp_games_one}. A~Way~Out preserves third-person player framing, whereas the cave scenes follow first-person perspectives.}
\label{fig:supp_games_two}
\end{figure*}

Fig.~\ref{fig:supp_five_sources} presents fifteen 6\,s CoWorld Model continuations across all five training sources (three per source), and Figs.~\ref{fig:supp_games_one} and~\ref{fig:supp_games_two} evaluate the same step-100 adapter on thirty scenes across ten unseen games driven by timed camera instructions.

\subsection{Embodied Manipulation Sequences}
\begin{figure*}[!p]
\centering
\includegraphics[width=\textwidth]{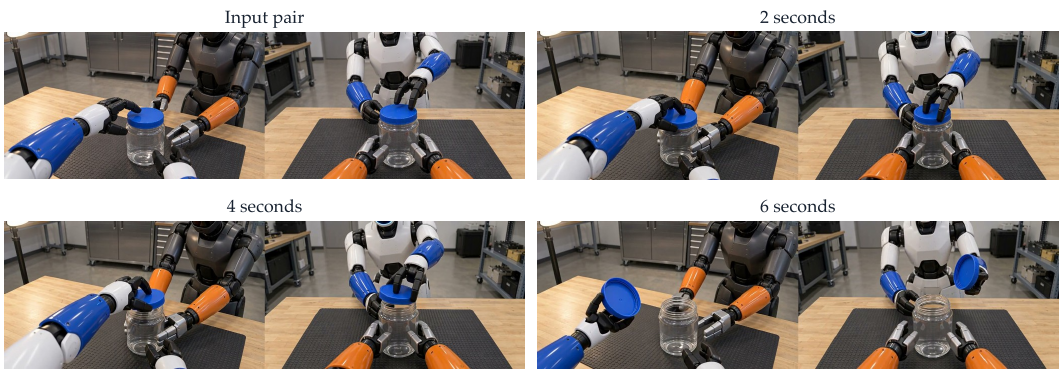}
\caption{Opening a jar over 6\,s. Robot~A twists the lid while robot~B braces the jar, keeping lid separation synchronized across both views. In this figure and Figs.~\ref{fig:supp_plate}--\ref{fig:supp_colander}, the initial pair is indexed as frame~0 and the subsequent panels show frames~48, 96, and 144 from the 24\,FPS step-100 rollout.}
\label{fig:supp_jar}
\vspace{20pt}
\includegraphics[width=\textwidth]{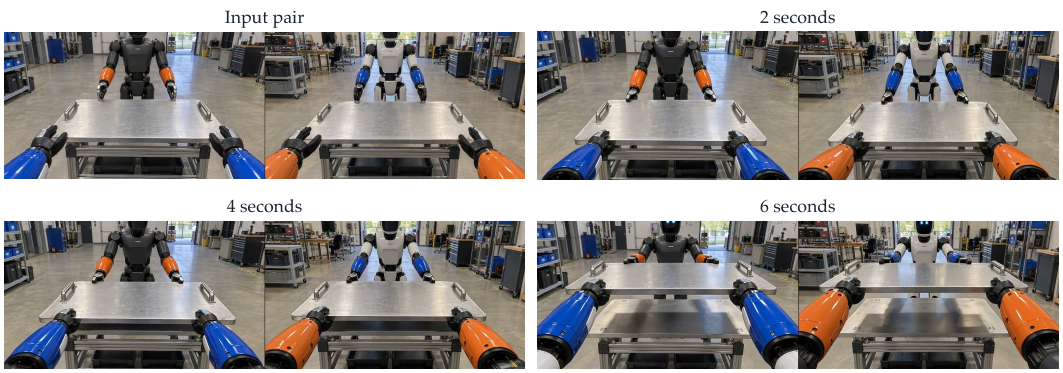}
\caption{Lifting a steel plate over 6\,s. The blue and orange grippers belong to opposite robots, with both viewpoints consistently reflecting the plate rising off the table.}
\label{fig:supp_plate}
\end{figure*}

\begin{figure*}[!p]
\centering
\includegraphics[width=\textwidth]{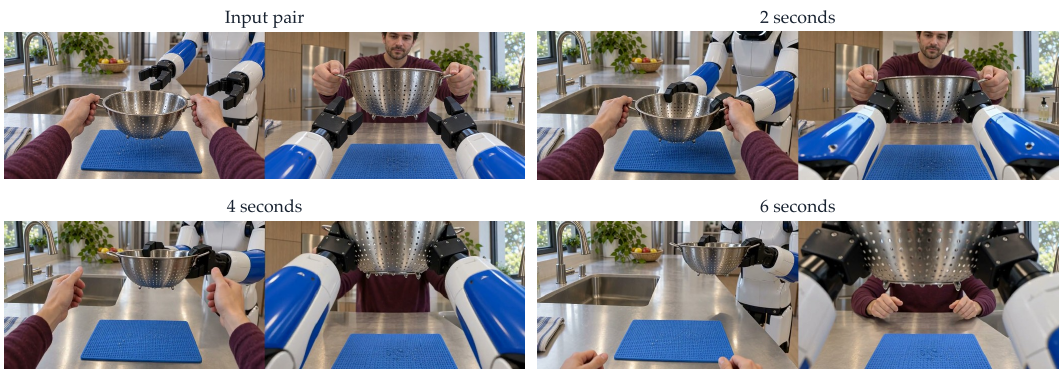}
\caption{Human--robot colander handoff over 6\,s. One view follows the human participant and the other follows the robot, maintaining coherent finger and gripper contact across the transfer.}
\label{fig:supp_colander}
\vspace{20pt}
\includegraphics[width=\textwidth]{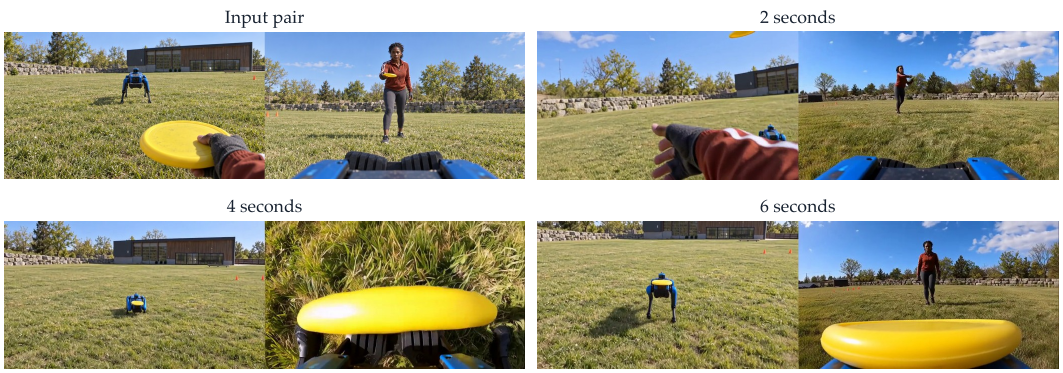}
\caption{A robot dog brings back the flying disc over 6\,s. The left view follows the thrower and the right view comes from the dog's front camera. At 2\,s the yellow disc has left the thrower's hand. At 4\,s it is visible at the dog's front gripper. By 6\,s the dog has run closer to the thrower with the disc still in its grip.}
\label{fig:supp_flying_disc}
\end{figure*}

Figs.~\ref{fig:supp_jar}--\ref{fig:supp_flying_disc} extend the four rows of Fig.~9 in the main paper to 6\,s, in the same order. Two robots open a jar or lift a steel plate, a person passes a colander to a robot, and a robot dog retrieves a flying disc thrown by a person. Each block reads left to right across the top row and then the bottom row, with both participant views paired at each timestamp.

\clearpage

%% file: dataset_refs.bib
@article{mw2metaworld,
 author={Hu, Teng and Lu, Mingchun and Wang, Yating and Zhang, Jiangning and Hao, Jinkun and Pan, Ye and Yi, Ran and Ma, Lizhuang and Tao, Dacheng},
 title={{MetaWorld}: Scaling Multi-Agent Video World Model from Single-View Video Data},
 journal={arXiv preprint arXiv:2606.02753},
 year={2026}
}

@article{mw2solaris,
 author={Savva, Georgy and Michel, Oscar and Lu, Daohan and Waiwitlikhit, Suppakit and Meehan, Timothy and Mishra, Dhairya and Poddar, Srivats and Lu, Jack and Xie, Saining},
 title={{Solaris}: Building a Multiplayer Video World Model in {Minecraft}},
 journal={arXiv preprint arXiv:2602.22208},
 year={2026}
}

@article{mw2multiworld,
 author={Wu, Haoyu and Yu, Jiwen and Zou, Yingtian and Liu, Xihui},
 title={{MultiWorld}: Scalable Multi-Agent Multi-View Video World Models},
 journal={arXiv preprint arXiv:2604.18564},
 year={2026}
}

@article{mw2mira,
 author={Hu, Anthony and Volhejn, V{\'a}clav and Rahary, Adrien Ramanana and others},
 title={Multiplayer Interactive World Models with Representation Autoencoders},
 journal={arXiv preprint arXiv:2607.05352},
 year={2026}
}

@inproceedings{mw2egoexo,
 author={Grauman, Kristen and Westbury, Andrew and Torresani, Lorenzo and others},
 title={{Ego-Exo4D}: Understanding Skilled Human Activity from First- and Third-Person Perspectives},
 booktitle={Proceedings of the IEEE/CVF Conference on Computer Vision and Pattern Recognition},
 pages={19383--19400},
 year={2024}
}

@article{mw2comind,
 author={Gavryushin, Alexey and Zhang, Dingxi and Huang, Zhao and Delitzas, Alexandros and Chen, Jiaqi and Ellis, Ben and Z{\"o}llner, Cedric and Patel, Manthan and Kaufmann, Manuel and Pollefeys, Marc and Wang, Xi},
 title={{CoMind}: Understanding Collaborative Human Activity from Multiple Minds and Views},
 journal={arXiv preprint arXiv:2607.06691},
 year={2026}
}

@article{mw2xego,
 author={Wang, Yunzhe and Hans, Soham and Ustun, Volkan},
 title={{X-Ego}: Acquiring Team-Level Tactical Situational Awareness via Cross-Egocentric Contrastive Video Representation Learning},
 journal={arXiv preprint arXiv:2510.19150},
 year={2025}
}

@misc{mw2egocs,
 author={Guo, Rongjin and Liang, Dong and Liu, Yuhao and Liu, Fang and Huang, Tianyu and Hancke, Gerhard P. and Lau, Rynson W. H.},
 title={{EgoCS-400K}: An Egocentric Gameplay Dataset for World Models},
 year={2026},
 howpublished={Project website},
 url={https://egocs-400k.github.io/}
}

@article{mw2dreamerv3,
 author={Hafner, Danijar and Pasukonis, Jurgis and Ba, Jimmy and Lillicrap, Timothy},
 title={Mastering Diverse Control Tasks through World Models},
 journal={Nature},
 volume={640},
 pages={647--653},
 year={2025}
}

@inproceedings{mw2genie,
 author={Bruce, Jake and Dennis, Michael and Edwards, Ashley and others},
 title={{Genie}: Generative Interactive Environments},
 booktitle={Proceedings of the 41st International Conference on Machine Learning},
 year={2024}
}

@inproceedings{mw2gamengen,
 author={Valevski, Dani and Leviathan, Yaniv and Arar, Moab and Fruchter, Shlomi},
 title={Diffusion Models Are Real-Time Game Engines},
 booktitle={International Conference on Learning Representations},
 year={2025}
}

@inproceedings{mw2diamond,
 author={Alonso, Eloi and Jelley, Adam and Micheli, Vincent and Kanervisto, Anssi and Storkey, Amos and Pearce, Tim and Fleuret, Fran{\c{c}}ois},
 title={Diffusion for World Modeling: Visual Details Matter in {Atari}},
 booktitle={Advances in Neural Information Processing Systems},
 year={2024}
}

@inproceedings{mw2ego4d,
 author={Grauman, Kristen and Westbury, Andrew and Byrne, Eugene and others},
 title={{Ego4D}: Around the World in 3,000 Hours of Egocentric Video},
 booktitle={Proceedings of the IEEE/CVF Conference on Computer Vision and Pattern Recognition},
 pages={18995--19012},
 year={2022}
}

@misc{mw2aea,
 author={{Project Aria}},
 title={{Aria Everyday Activities Dataset}},
 howpublished={Project Aria documentation},
 url={https://facebookresearch.github.io/projectaria_tools/docs/open_datasets/aria_everyday_activities_dataset},
 note={Accessed: Nov. 19, 2026}
}

@inproceedings{mw2sekai,
 author={Li, Zhen and Li, Chuanhao and Mao, Xiaofeng and others},
 title={{Sekai}: A Video Dataset towards World Exploration},
 booktitle={Advances in Neural Information Processing Systems, Datasets and Benchmarks Track},
 year={2025}
}

@article{mw2sekai2,
 author={He, Kang and Peng, Wenshuo and Gao, Zihui and Tan, Jiaming and Zhang, Kaipeng and Ge, Yongtao},
 title={{Sekai2}: From World Exploration to Interactive World Modeling},
 journal={arXiv preprint arXiv:2608.09449},
 year={2026}
}

@inproceedings{mw2spatialvid,
 author={Wang, Jiahao and Yuan, Yufeng and Zheng, Rujie and others},
 title={{SpatialVID}: A Large-Scale Video Dataset with Spatial Annotations},
 booktitle={Proceedings of the IEEE/CVF Conference on Computer Vision and Pattern Recognition},
 year={2026},
 pages={42592--42603}
}

@inproceedings{mw2omniworld,
 author={Zhou, Yang and Wang, Yifan and Zhou, Jianjun and others},
 title={{OmniWorld}: A Multi-Domain and Multi-Modal Dataset for {4D} World Modeling},
 booktitle={International Conference on Learning Representations},
 year={2026}
}

@article{mw2wildworld,
 author={Li, Zhen and Meng, Zian and Shi, Shuwei and Peng, Wenshuo and Wu, Yuwei and Zheng, Bo and Li, Chuanhao and Zhang, Kaipeng},
 title={{WildWorld}: A Large-Scale Dataset for Dynamic World Modeling with Actions and Explicit State toward Generative {ARPG}},
 journal={arXiv preprint arXiv:2603.23497},
 year={2026}
}

@inproceedings{mw2retroact,
 author={Savov, Nedko and Kazemi, Naser and Mahdi, Mohammad and Paudel, Danda Pani and Wang, Xi and Van Gool, Luc},
 title={Exploration-Driven Generative Interactive Environments},
 booktitle={Proceedings of the IEEE/CVF Conference on Computer Vision and Pattern Recognition},
 year={2025}
}

@article{mw2multiego,
 author={Li, Bate and Zhong, Houqiang and Cheng, Zhengxue and Hu, Qiang and Wang, Qiang and Song, Li and Zhang, Wenjun},
 title={{MultiEgo}: A Multi-View Egocentric Video Dataset for {4D} Scene Reconstruction},
 journal={arXiv preprint arXiv:2512.11301},
 year={2025}
}

@article{mw2ego1k,
 author={Lee, Jae Yong and Scharstein, Daniel and Bapat, Akash and others},
 title={{Ego-1K}: A Large-Scale Multiview Video Dataset for Egocentric Vision},
 journal={arXiv preprint arXiv:2603.13741},
 year={2026}
}

@article{h3world,
 title={{H3-World}: Turning Language Understanding into World Control},
 author={Chen, Danze and Wang, Zeqing and Lin, Ziyue and Yang, Xingyi and Jin, Yeying},
 journal={arXiv preprint arXiv:2609.01560},
 year={2026}
}

@article{mw2matrixgame,
 author={Zhang, Yifan and Peng, Chunli and Wang, Boyang and Wang, Puyi and Zhu, Qingcheng and Kang, Fei and Jiang, Biao and Gao, Zedong and Li, Eric and Liu, Yang and Zhou, Yahui},
 title={{Matrix-Game}: Interactive World Foundation Model},
 journal={arXiv preprint arXiv:2506.18701},
 year={2025}
}

@article{mw2matrixgame2,
 author={He, Xianglong and Peng, Chunli and Liu, Zexiang and Wang, Boyang and Zhang, Yifan and Cui, Qi and Kang, Fei and Jiang, Biao and An, Mengyin and Ren, Yangyang and Xu, Baixin and Guo, Hao-Xiang and Gong, Kaixiong and Wu, Size and Li, Wei and Song, Xuchen and Liu, Yang and Li, Yangguang and Zhou, Yahui},
 title={{Matrix-Game 2.0}: An Open-Source, Real-Time, and Streaming Interactive World Model},
 journal={arXiv preprint arXiv:2508.13009},
 year={2025}
}

@article{mw2worldplay,
 author={Sun, Wenqiang and Zhang, Haiyu and Wang, Haoyuan and Wu, Junta and Wang, Zehan and Wang, Zhenwei and Wang, Yunhong and Zhang, Jun and Wang, Tengfei and Guo, Chunchao},
 title={{WorldPlay}: Towards Long-Term Geometric Consistency for Real-Time Interactive World Modeling},
 journal={arXiv preprint arXiv:2512.14614},
 year={2025}
}

@article{mw2solarwm,
 author={Huang, Junchao and Fang, Guian and Qian, Shengju and Kong, Xianghao and Zhao, Zhuoran and Huang, Wei and Du, Yihua and Zhang, Zixin and Cui, Justin and Gu, Yuchao and Chen, Yukang and Hu, Xinting and He, Tianyu and Shi, Shaoshuai and Tian, Zhuotao and Wang, Xin and Shou, Mike Zheng and Jiang, Li},
 title={{SolarWM}: Open Data and Scalable Training for Long-Horizon Video World Models},
 journal={arXiv preprint arXiv:2609.02886},
 year={2026}
}

@article{ultravideo,
 title={{UltraVideo}: High-Quality {UHD} Video Dataset with Comprehensive Captions},
 author={Xue, Zhucun and Zhang, Jiangning and Hu, Teng and He, Haoyang and Chen, Yinan and Cai, Yuxuan and Wang, Yabiao and Wang, Chengjie and Liu, Yong and Li, Xiangtai and Tao, Dacheng},
 journal={arXiv preprint arXiv:2506.13691},
 year={2025}
}

@article{mw2worldmodels,
 author={Ha, David and Schmidhuber, J{\"u}rgen},
 title={World Models},
 journal={arXiv preprint arXiv:1803.10122},
 year={2018}
}

@inproceedings{mw2planet,
 author={Hafner, Danijar and Lillicrap, Timothy and Fischer, Ian and Villegas, Ruben and Ha, David and Lee, Honglak and Davidson, James},
 title={Learning Latent Dynamics for Planning from Pixels},
 booktitle={Proceedings of the 36th International Conference on Machine Learning},
 pages={2555--2565},
 year={2019}
}

@inproceedings{mw2unisim,
 author={Yang, Sherry and Du, Yilun and Ghasemipour, Kamyar and Tompson, Jonathan and Kaelbling, Leslie and Schuurmans, Dale and Abbeel, Pieter},
 title={Learning Interactive Real-World Simulators},
 booktitle={International Conference on Learning Representations},
 year={2024}
}

@misc{mw2genie3,
 author={Parker-Holder, Jack and Fruchter, Shlomi},
 title={{Genie 3}: A New Frontier for World Models},
 howpublished={Google DeepMind blog},
 year={2025},
 month=aug,
 url={https://deepmind.google/blog/genie-3-a-new-frontier-for-world-models/}
}

@article{mw2matrixgame3,
 author={Wang, Zile and Liu, Zexiang and Li, Jiaxing and Huang, Kaichen and Xu, Baixin and Kang, Fei and An, Mengyin and Wang, Peiyu and Jiang, Biao and Wei, Yichen and Xietian, Yidan and Pei, Jiangbo and Hu, Liang and Jiang, Boyi and Xue, Hua and Wang, Zidong and Sun, Haofeng and Li, Wei and Ouyang, Wanli and He, Xianglong and Liu, Yang and Li, Yangguang and Zhou, Yahui},
 title={{Matrix-Game 3.0}: Real-Time and Streaming Interactive World Model with Long-Horizon Memory},
 journal={arXiv preprint arXiv:2604.08995},
 year={2026}
}

@article{mw2matrixgame4,
 author={Zhang, Jihai and Qian, Runjia and Kong, Kaiqin and Jiang, Biao and Wang, Puyi and Chen, Siru and Li, Tianle and Chen, Guanjie and Wu, Junyi and Chen, Chubin and Li, Yuanhang and Huang, Kaichen and Zhang, Haobo and Li, Yangguang and Yu, Wei and Chen, Guibin and Cheng, Yu and Zhou, Yahui},
 title={{Matrix-Game 4.0}: Harnessing Video Models for Real-Time Playable Game Worlds},
 journal={arXiv preprint arXiv:2610.27999},
 year={2026}
}

@article{mw2gammaworld,
 author={Liu, Fangfu and He, Kai and Shen, Tianchang and Cao, Tianshi and Fidler, Sanja and Duan, Yueqi and Gao, Jun and Gilitschenski, Igor and Wang, Zian and Ren, Xuanchi},
 title={{Gamma-World}: Generative Multi-Agent World Modeling Beyond Two Players},
 journal={arXiv preprint arXiv:2605.28816},
 year={2026}
}

@article{mw2prismaworld,
 author={Sun, Huiqiang and Peng, Zhan and Wu, Size and Wang, Kun and Liao, Kang and Wang, Dianyi and Zeng, Xingyu and Jin, Sheng and Li, Yangguang and Cao, Zhiguo and Liu, Ziwei and Li, Wei},
 title={{Prisma-World}: Camera-Controllable Multi-Agent Video World Model},
 journal={arXiv preprint arXiv:2606.09507},
 year={2026}
}

@article{mw2consistworld,
 author={Xu, Qianxun and Zeng, Xianfang and Liao, Xinyao and Cheng, Wei and Yu, Gang and Zhang, Chi},
 title={{ConsistWorld}: Evidence Routing for Consistent Multi-Agent World Models},
 journal={arXiv preprint arXiv:2609.22641},
 year={2026}
}

@article{mw2multics,
 author={Huang, Kaiyi and Yu, Wangbo and Huang, Yukun and Yu, Jiwen and Liu, Kunhao and Yang, Donglin and Hu, Wenbo and Shan, Ying and Liu, Xihui},
 title={{Multics}: Generative Multi-Player World Model with Hierarchical Communication},
 journal={arXiv preprint arXiv:2610.17201},
 year={2026}
}

@article{mw2mass,
 author={Cai, Ziqi and Yang, Siqi and Wang, Yimu and Gao, Zixian and Liu, Yunheng and Weng, Shuchen and Wu, Erwin and Zhang, Kaipeng and Shi, Boxin},
 title={{MASS}: Multiplayer World Models with Authoritative Shared State},
 journal={arXiv preprint arXiv:2608.06257},
 year={2026}
}

@article{mw2worldcast,
 author={Ye, Ziyang and Huang, Junchao and Zhang, Evelyn and Xie, Zhihao and Zhang, Ruicheng and Han, Boyao and Ban, Litao and Wang, Ziye and Hu, Xinting and Shi, Shaoshuai and Tian, Zhuotao and Jiang, Li},
 title={{WorldCast}: Distributed Multiplayer World Models},
 journal={arXiv preprint arXiv:2610.12412},
 year={2026}
}

@article{mw2liveact,
 author={Wang, Xinyu and Shi, Huafeng and Ma, Yue and Meng, Zijie and Xi, Teng and Chen, Yuzhuo and Wang, Yucheng and Zhang, Ruicheng and Zhang, Guoxin and Wan, Pengfei and Li, Xiu and Zhan, Fangneng},
 title={{LiveAct}: Towards Real-Time Multi-Agent World Models with Heterogeneous Action Interfaces},
 journal={arXiv preprint arXiv:2610.29408},
 year={2026}
}

@inproceedings{mw2playingfordata,
 author={Richter, Stephan R. and Vineet, Vibhav and Roth, Stefan and Koltun, Vladlen},
 title={Playing for Data: Ground Truth from Computer Games},
 booktitle={European Conference on Computer Vision},
 year={2016},
 pages={102--118},
 doi={10.1007/978-3-319-46475-6_7}
}

@article{mw2gtahuman,
 author={Cai, Zhongang and Zhang, Mingyuan and Ren, Jiawei and Wei, Chen and Ren, Daxuan and Lin, Zhengyu and Zhao, Haiyu and Yang, Lei and Loy, Chen Change and Liu, Ziwei},
 title={Playing for {3D} Human Recovery},
 journal={IEEE Transactions on Pattern Analysis and Machine Intelligence},
 year={2024},
 doi={10.1109/TPAMI.2024.3450537}
}

@misc{mw2fivem,
 author={{Cfx.re}},
 title={{FiveM}: A Multiplayer Modification Framework for {GTA V}},
 howpublished={Project website},
 url={https://fivem.net/},
 note={Accessed: Oct. 26, 2026}
}

@misc{mw2polisv1,
 author={{xixibuxixi}},
 title={{Polis v1 (360p)}},
 year={2026},
 howpublished={Hugging Face dataset repository},
 url={https://huggingface.co/datasets/xixibuxixi/polis-v1},
 note={Accessed: Oct. 26, 2026}
}

@misc{mw2polisfixedskins,
 author={{xixibuxixi}},
 title={{Polis} Two-Player Fixed-Skin Release},
 year={2026},
 howpublished={Hugging Face dataset release},
 url={https://huggingface.co/datasets/xixibuxixi/polis-v1/tree/main/fixed_skins_20260917},
 note={Release fixed\_skins\_20260917. Accessed: Oct. 26, 2026}
}

@misc{mw2counterstrike1k,
 author={Ramesh, Anirudhh},
 title={{CounterStrike-1K}: Synchronized {Multi-POV Counter-Strike 2} for World Modeling},
 year={2026},
 howpublished={Hugging Face dataset},
 url={https://huggingface.co/datasets/ArnieRamesh/CounterStrike-1K},
 note={Version 1.0.0}
}

@inproceedings{mw2lora,
 author={Hu, Edward J. and Shen, Yelong and Wallis, Phillip and Allen-Zhu, Zeyuan and Li, Yuanzhi and Wang, Shean and Wang, Lu and Chen, Weizhu},
 title={{LoRA}: Low-Rank Adaptation of Large Language Models},
 booktitle={International Conference on Learning Representations},
 year={2022}
}

@article{mw2solarrenderer,
 author={Fang, Guian and Qian, Shengju and Lu, Dongyue and Huang, Junchao and Jiang, Lutao and Wang, Xin and Song, Yiren and Jiang, Li and Shou, Mike Zheng},
 title={{SolarRenderer}: Few-Step Generative Reference Rendering},
 journal={arXiv preprint arXiv:2610.28630},
 year={2026}
}

@article{mw2meworld,
 author={Chung, Dahyun and Jin, Siyoon and Choi, Hyunwook and An, Honggyu and Seo, Junyoung and Kim, Hyunsung and Kim, Seung Wook and Kim, Seungryong},
 title={Multi-Agent Egocentric World Model with Fine-Grained Embodied Interaction},
 journal={arXiv preprint arXiv:2610.12299},
 year={2026}
}

@inproceedings{mw2icworld,
 author={Wu, Fan and Wei, Jiacheng and Li, Ruibo and Xu, Yi and Li, Junyou and Ye, Deheng and Lin, Guosheng},
 title={{IC-World}: In-Context Generation for Shared World Modeling},
 booktitle={European Conference on Computer Vision},
 year={2026}
}

@article{mw2cocodeworld,
 author={Li, Qirui and Zhang, Xin and Chen, Yabo and Hao, Jinkun and Rosin, Paul L. and Lai, Yu-Kun and Huang, Haibin and Chen, Yin and Yi, Ran and Zhang, Chi},
 title={{CoCode-World}: Shared {3D} Proxy Representation for Multi-Player World Models},
 journal={arXiv preprint arXiv:2611.15602},
 year={2026}
}

@inproceedings{mw2combo,
 author={Zhang, Hongxin and Wang, Zeyuan and Lyu, Qiushi and Zhang, Zheyuan and Chen, Sunli and Shu, Tianmin and Dariush, Behzad and Lee, Kwonjoon and Du, Yilun and Gan, Chuang},
 title={{COMBO}: Compositional World Models for Embodied Multi-Agent Cooperation},
 booktitle={International Conference on Learning Representations},
 year={2025}
}

@inproceedings{mw2dover,
 author={Wu, Haoning and Zhang, Erli and Liao, Liang and Chen, Chaofeng and Hou, Jingwen and Wang, Annan and Sun, Wenxiu and Yan, Qiong and Lin, Weisi},
 title={Exploring Video Quality Assessment on User Generated Contents from Aesthetic and Technical Perspectives},
 booktitle={Proceedings of the IEEE/CVF International Conference on Computer Vision},
 pages={20087--20097},
 year={2023},
 doi={10.1109/ICCV51070.2023.01843}
}

@inproceedings{mw2clip,
 author={Radford, Alec and Kim, Jong Wook and Hallacy, Chris and Ramesh, Aditya and Goh, Gabriel and Agarwal, Sandhini and Sastry, Girish and Askell, Amanda and Mishkin, Pamela and Clark, Jack and Krueger, Gretchen and Sutskever, Ilya},
 title={Learning Transferable Visual Models From Natural Language Supervision},
 booktitle={Proceedings of the 38th International Conference on Machine Learning},
 pages={8748--8763},
 year={2021}
}

@inproceedings{mw2raft,
 author={Teed, Zachary and Deng, Jia},
 title={{RAFT}: Recurrent All-Pairs Field Transforms for Optical Flow},
 booktitle={European Conference on Computer Vision},
 pages={402--419},
 year={2020},
 doi={10.1007/978-3-030-58536-5_24}
}
